\documentclass[10pt,twocolumn,letterpaper]{article}
\usepackage[pagenumbers]{cvpr}

\usepackage{booktabs}
\usepackage{multirow}
\usepackage{pifont}

\usepackage[table]{xcolor}
\usepackage{cuted}
\usepackage{arydshln}

\definecolor{cvprblue}{rgb}{0.21,0.49,0.74}
\usepackage[pagebackref,breaklinks,colorlinks,allcolors=cvprblue]{hyperref}

\def\confName{CVPR}
\def\confYear{2027}

\title{The True Teacher Is Data: Matching Diffusion Rollouts to Data Distributions}

\author{%
Zeyu Jiang\textsuperscript{1,2}\quad
Lai Man Po\textsuperscript{1,*}\quad
Yuying Hao\textsuperscript{2}\quad
Xinlong Sun\textsuperscript{2,*}\\
Xuyuan Xu\textsuperscript{3}\quad
Guoping Gong\textsuperscript{3}\quad
Yexin Wang\textsuperscript{3}\quad
Xi Chen\textsuperscript{2,\ensuremath{\dagger}}\\[4pt]
{\normalsize
\textsuperscript{1}City University of Hong Kong\quad
\textsuperscript{2}Tencent Video\quad
\textsuperscript{3}Magic Light Inc.}\\
{\small \textsuperscript{*}Corresponding authors\quad
\textsuperscript{\ensuremath{\dagger}}Project leader}
}

\begin{document}
\maketitle

\begin{abstract}
Diffusion post-training typically relies on teacher scores or intermediate predictions, which are inaccessible for black-box generators and constrain the student to the teacher's distribution.
Direct fine-tuning supervises forward-noised data, leaving the model's sampling states unsupervised. 
We propose Data-aligned Rollout Distribution Matching (DaRo), with supervision signals derived solely from target images.
DaRo constructs a distribution corridor by matching rollout-state distributions at each step to those of target images noised to the same level. 
It measures energy distance between token feature distributions from a frozen visual encoder to encourage mode coverage. Each loss updates only the step that produced the corresponding state, avoiding backpropagation through the full rollout.
Across Qwen-Image, Z-Image and HunyuanImage-3.0, DaRo consistently improves image quality over teacher-based and reward-based post-training baselines, shifts the output distribution toward the target data, and preserves substantially more sample diversity than existing few-step models.
The code and project page is available at \href{https://baojudezeze.github.io/DaRo/}{https://baojudezeze.github.io/DaRo/}.
\end{abstract}

\begin{figure}[t]
    \centering
    \includegraphics[width=\columnwidth]{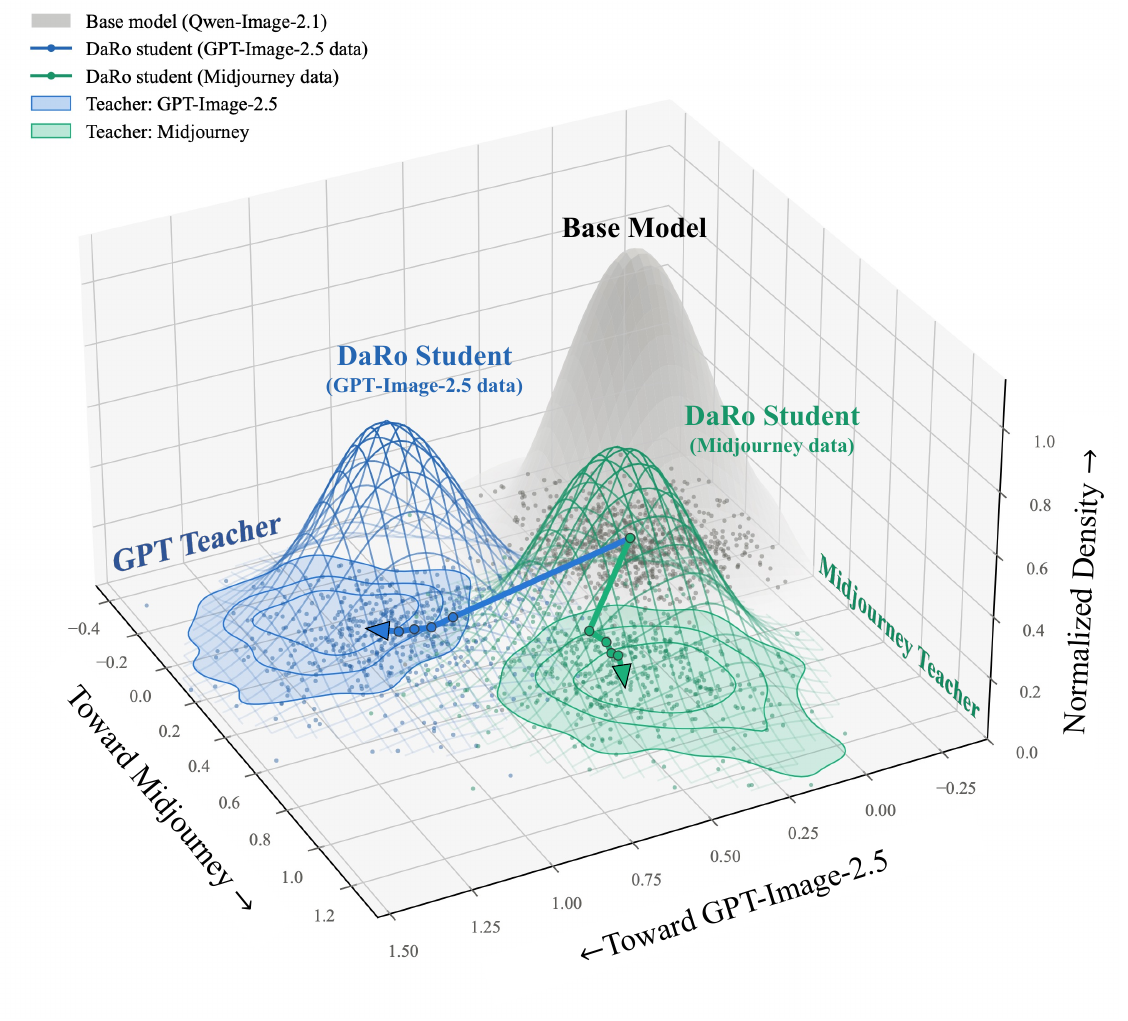}
    \caption{\textbf{Teacher-directed distribution shifts under DaRo}.
    The SigLIP2 features are projected onto axes derived from teacher mean shifts relative to Qwen-Image-2.1.
    Surfaces show normalized kernel density estimates for the base model and final students, and floor contours show teacher densities.
    Checkpoint centroids trace shifts toward GPT-Image-2.5 (blue) and Midjourney (green).}
    \label{fig:teaser}
\end{figure}

\section{Introduction}
\label{sec:intro}
Visual generative models have advanced rapidly, and many open-source models can now produce high-fidelity images~\cite{qwenimage,hunyuan,zimage,flux,hidream} and videos~\cite{hunyuanvideo,minimaxh3,wan,ltx2}.
Current research primarily aims to improve generation quality while reducing sampling time through representative approaches including adversarial distillation~\cite{ADD,LADD,ufogen}, distribution matching~\cite{Diff-Instruct,dmd,dmd2,few-step}, consistency models~\cite{cm,lcm,scm}, and on-policy distillation~\cite{piflow,dopsd,danceopd,SMD}, which typically rely on teacher models' intermediate states for supervision.
Yet in many practical scenarios, powerful image and video teachers (e.g., GPT-Image-2.5, Nano-Banana and Seedance~\cite{seedance1,seedance2,gpt4o}) are accessible only as black-box samplers: providing final images or videos without exposing scores, intermediate states, or even their underlying architectures.
Under these circumstances, the aforementioned methods cannot obtain the required supervision from black-box teachers. 
Another issue arises from the teachers themselves: training primarily targets matching the teacher's distribution.
However, the teacher model itself is an approximation of real data,  so the performance of such methods is largely bounded by the teacher's own generative capability~\cite{ict,dmd2,dmdr,sida}. 
This nested paradigm, in which \textbf{“the base model learns from real data, and the student learns from its own base model,”} constrains models from realizing their learning potential.

Generative modeling is fundamentally a distribution-matching problem: the model distribution is optimized to match the target data distribution~\cite{drifting,iRDM}.
The practical challenge is to turn this objective into a training signal for few-step generation.
Distillation typically obtains this signal from a pretrained teacher, usually the base model itself, whose scores or velocities provide dense supervision across noise levels.
Even recent methods that use additional supervision to help students surpass their teachers~\cite{dmd2,sida,advdmd,dmdr,stepopd} still rely on these intermediate predictions.
Deriving supervision directly from samples is harder for few-step generation, regression onto individual targets (as in SFT) can average velocities at path crossings and blur outputs~\cite{flowmatching,rectifiedflow}, while both pixel-space and adversarial discrepancies are difficult to estimate and optimize at scale.
Recent studies, however, show that pretrained feature spaces make it possible to compare generated and target distributions directly from samples~\cite{few-step,fd-loss}.
Several methods thus learn from final samples alone, using adversarial discriminators~\cite{DMAD,AFD,blackboxopd} or kernel discrepancies in pretrained feature spaces~\cite{iRDM,ViRDM,drifting}.

Following this distribution-level view, we propose \textbf{Da}ta-aligned \textbf{Ro}llout Distribution Matching (\textbf{DaRo}), a post-training method that treats the target data as the teacher, whether the data consist of real images or samples from a black-box generator.
Unlike distribution matching on the teacher's intermediate states or distribution matching restricted to the final generated images, DaRo derives supervision directly from target-data features and applies a feature-distribution matching objective to the noisy state at each rollout step. This step-local supervision guides rollout feature distributions toward the target along a path we refer to as a \textbf{Distribution Corridor}. 
Within this corridor, supervision covers the entire generation trajectory while keeping gradients local to each step.
Moreover, compared with distillation and reinforcement learning (RL) methods that reduce output diversity~\cite{dmd2,advdmd,rewardhacking1}, DaRo preserves more of the base model's output diversity.
Fig.~\ref{fig:teaser} shows how the output distribution of Qwen-Image-2.1 shifts in feature space toward the corresponding target when supervised with images from GPT-Image-2.5 or Midjourney.
Overall, our contributions can be summarized as follows:
\begin{itemize}
    \item We propose \emph{DaRo}, a post-training method that learns directly from target images without access to teacher scores or intermediate states, allowing the model to shift its output distribution beyond that of the base model.
    \item We explore the feasibility of using target-image feature distributions as direct supervision, where the \emph{Distribution Corridor} applies energy-distance matching to patch-token distributions at each rollout step, offering a reference for future data-driven post-training research.
    \item We construct DaRo Multi-Distribution Dataset (\emph{DaRo-MD}), a large-scale dataset spanning distinct distributions across multiple sources for evaluating distribution shifts.
\end{itemize}

\begin{figure}[t]
    \centering
    \includegraphics[width=\columnwidth]{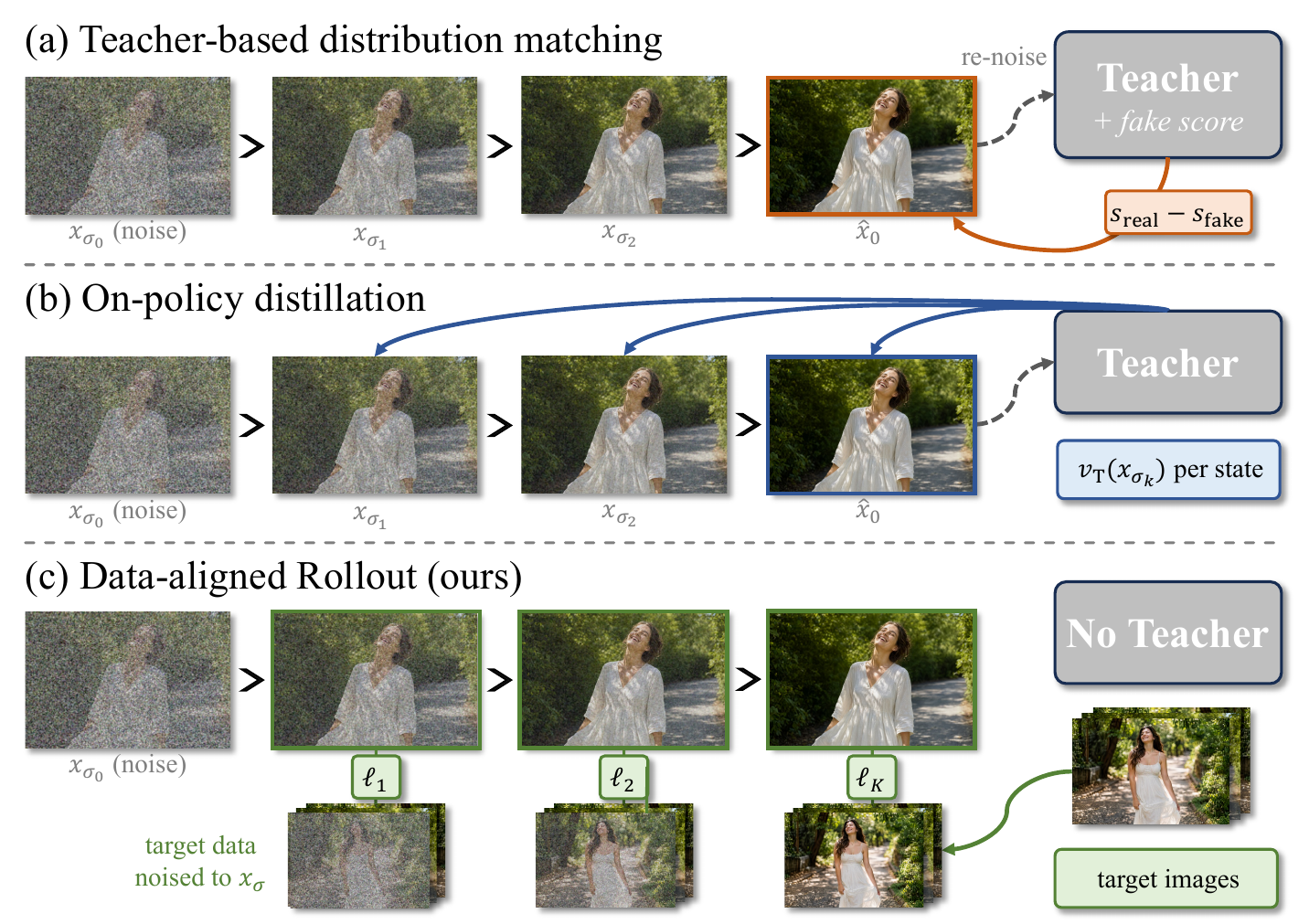}
    \caption{\textbf{Supervision for few-step post-training.}
    \textbf{(a)} Teacher-based distribution matching uses teacher and fake score differences on re-noised outputs.
    \textbf{(b)} On-policy distillation queries the teacher for velocities at student rollout states.
    \textbf{(c)} DaRo matches rollout distributions to targets at corresponding noise levels.
    }
    \label{fig:rw}
\end{figure}

\begin{figure*}[t]
    \centering
    \includegraphics[width=\textwidth]{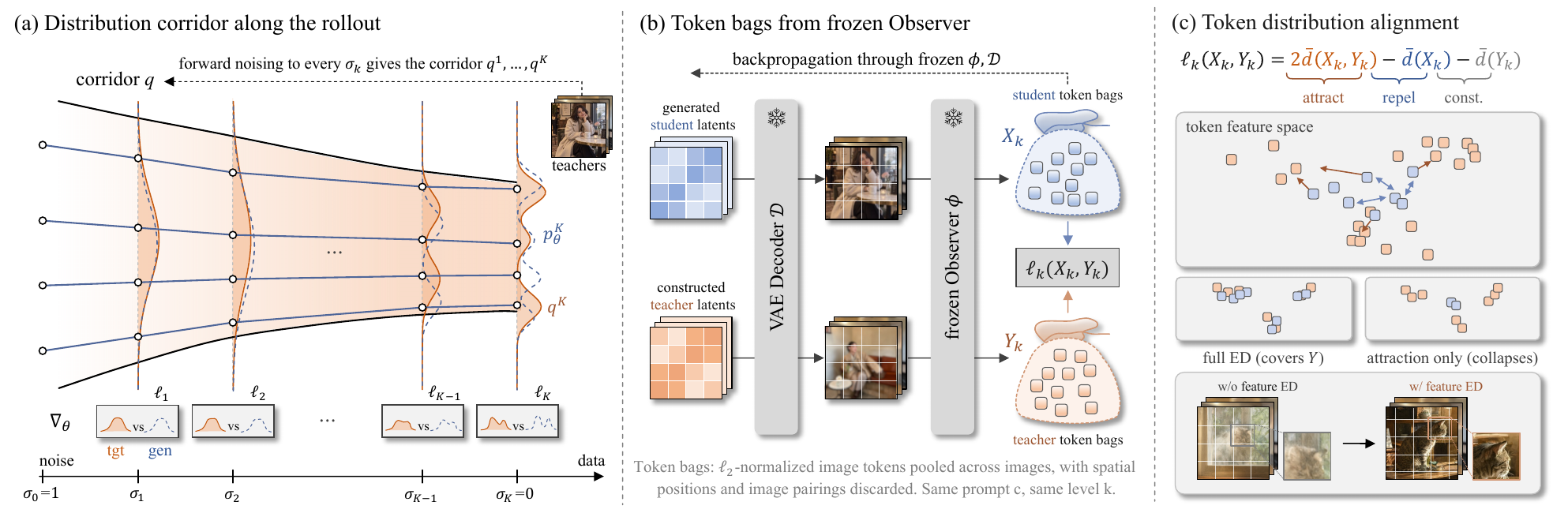}
    \caption{\textbf{Overview of DaRo.}
    \textbf{(a)} Forward noising of teacher latents defines the corridor $q^1,\dots,q^K$ for supervising rollout marginals $p_\theta^k$ at noise levels $\sigma_k$. Stop-gradient confines $\ell_k$ to the step producing $s_k$.
    \textbf{(b)} The frozen VAE decoder $\mathcal{D}$ and Observer $\phi$ map student states and noised teacher latents to normalized patch-token bags $X_k$ and $Y_k$ for the same prompt and noise level.
    \textbf{(c)} The energy distance $\ell_k(X_k,Y_k)$ attracts student tokens toward teacher tokens and repels them from one another, encouraging coverage of the target feature distribution.}
    \label{fig:method}
\end{figure*}

\section{Related Work}
\paragraph{Supervision signals for post-training.}
Whether distilling a model into few steps or further improving its quality, post-training can draw signals from reward models, teachers, or data.
1) Reward and preference methods~\cite{diffusion-dpo,flow-grpo,dmdr,imagereward, DDPO} rely on reward models or preference data and are prone to reward hacking. Many studies~\cite{rewardhacking1,rewardhacking2,rewardhacking3,rewardhacking4} have shown that such optimization can reduce diversity by collapsing onto a small number of high-reward modes.
2) Teacher-based methods query a teacher: distribution matching~\cite{dmd,dmd2,dmdr} uses teacher and fake score differences as gradients (Fig.~\ref{fig:rw}); on-policy distillation~\cite{piflow,danceopd,SMD,dopsd} regresses teacher velocities on model-generated states; adversarial distillation~\cite{ADD,LADD} and patch-level kernel distances~\cite{SwD} use teacher denoising targets or features. These signals require access to teacher internals, which proprietary models typically do not expose.
3) Data provides classical supervision through regression in pretraining and SFT~\cite{ddpm,flowmatching}, as well as distribution-level objectives, from early kernel and feature-moment matching~\cite{gmmn,mmdgan,gfmn} to recent scoring rules and feature distribution matching~\cite{distributional,Varflow,MMD-DDM,drifting,fd-loss,iRDM}. However, SFT can disrupt distilled models' few-step generation~\cite{dopsd}, while discriminator-based methods~\cite{blackboxopd,AFD,DMAD} can exploit a few discriminative cues when distributions differ substantially~\cite{arjovsky2017towards,iRDM}, undermining distributional alignment.
In this context, DaRo derives supervision directly from data features without relying on a predefined reward paradigm or a teacher model, enabling it to surpass the generative capabilities of the base model.

\paragraph{Imitation learning and on-policy training.}
\vspace{-0.5em}
Standard diffusion training and SFT use noisy states obtained by applying forward diffusion to training data, whereas sampling operates on intermediate states generated by the model's own reverse denoising process; this training--sampling mismatch is known as \textit{exposure bias}~\cite{exposurebias1,exposurebias2,exposurebias3}. 
Behavior cloning in \textit{imitation learning} faces the similar problem: a learner trained solely on expert-visited states accumulates errors once it drifts away from them~\cite{dagger,imitationlearning3}.
Imitation learning provides two approaches: querying an expert at learner-visited states~\cite{dagger}, or matching expert state(-action) visitation distributions when only demonstrations are available~\cite{gail,ghasemipour}. On-policy diffusion training typically follows the former, querying teacher scores or velocities along model rollouts~\cite{dmd2,piflow,danceopd,SMD,dopsd,selfforcing}; TDM~\cite{TDM} further matches distributions at intermediate rollout steps, but obtains the matching signal from teacher and auxiliary fake scores.
When only endpoint data are available, model-generated intermediate states generally lack ground-truth targets. Distribution matching offers supervision but can require large sample sizes for reliable estimation~\cite{fd-loss,iRDM}. Existing methods compare only final outputs or single-step clean predictions~\cite{MMD-DDM,fd-loss,iRDM,ViRDM,Varflow}.
DaRo follows the second approach with stepwise supervision, matching rollout states to reference data noised to the same level.

\section{Method}
\subsection{Problem Setup}
Consider a text-conditioned flow matching model~\cite{flowmatching,rectifiedflow} operating in the latent space of a frozen VAE with encoder $\mathcal{E}$ and decoder $\mathcal{D}$. For an image latent $z=\mathcal{E}(x)$, the forward process is
\begin{equation}
z_\sigma=(1-\sigma)\,z+\sigma\,\epsilon,\qquad \epsilon\sim\mathcal{N}(0,I),
\label{eq:forward}
\end{equation}
and the network $v_\theta(z_\sigma,\sigma,c)$ learns the velocity field associated with this forward process, conditioned on a text prompt $c$. Sampling starts from $s_0\sim\mathcal{N}(0,I)$ and proceeds over fixed noise levels $1=\sigma_0>\dots>\sigma_K=0$:
\begin{equation}
s_{k+1}=s_k+(\sigma_{k+1}-\sigma_k)\,v_\theta(s_k,\sigma_k,c).
\label{eq:sampler}
\end{equation}
We call $s_0\to\dots\to s_K$ the \textit{rollout} and $s_k$ the \textit{state} at rollout level $k$. The distributions of $s_k$ and the decoded image $\mathcal{D}(s_K)$ are denoted by $p_\theta^k(\cdot\mid c)$ and $p_\theta(\cdot\mid c)$, respectively.
Given a pretrained model $\theta_0$ and a dataset of teacher images (from teacher model) paired with text prompts:
\begin{equation}
\mathcal{S}=\big\{\big(c_i,\{x_i^{(m)}\}_{m=1}^{M_i}\big)\big\}_{i=1}^{n},
\label{eq:dataset}
\end{equation}
where the teacher images $x_i^{(m)}$ for each prompt $c_i$ serve as target images and are treated as i.i.d.\ samples from the target distribution $p_{\mathrm{tgt}}(\cdot\mid c_i)$. Using only $\mathcal{S}$ for supervision, we aim to update $\theta$ so that the rollout distribution $p_\theta(\cdot\mid c)$ induced by Eq.~\eqref{eq:sampler} approaches $p_{\mathrm{tgt}}(\cdot\mid c)$. This raises two questions: \textbf{where} to constrain the generated distribution to mitigate exposure bias, and \textbf{how} the data can provide a supervision signal in the absence of paired targets for individual rollout states.

\subsection{Distribution Corridor along Rollouts}
We first consider where supervision is applied during training. 
A T2I generator can be viewed as a distribution transporter: its velocity field $v_\theta$ carries the Gaussian prior toward a prompt-conditioned target through intermediate distributions $p_\theta^0,\dots,p_\theta^K$.
As shown in Fig.~\ref{fig:method}(a), we supervise each rollout marginal after the initial state with its target distribution from the forward noising path in \cref{eq:forward}. At noise level $\sigma_k$, this distribution $q^k(\cdot\mid c)$ is obtained by noising target latents $\mathcal{E}(x)$, with $x\sim p_{\mathrm{tgt}}(\cdot\mid c)$, to $\sigma_k$.
For an ideal sampler along the path of \cref{eq:forward}, the level-$k$ state follows $q^k(\cdot\mid c)$, the distribution of teacher latents $\mathcal{E}(x)$, $x\sim p_{\mathrm{tgt}}(\cdot\mid c)$, noised to $\sigma_k$.
With $\sigma_0=1$ and $\sigma_K=0$, these targets connect the Gaussian prior to the target latent distribution. 
They depend only on the forward process and can be constructed for any number of steps and noise schedule without observing a specific sampling trajectory.
Since $p_\theta^0=q^0$ by construction, we call $q^1,\dots,q^K$ a Distribution Corridor and train each rollout-state marginal $p_\theta^k(\cdot\mid c)$ instead of individual trajectories to match $q^k$.

Specifically, for a prompt $c_i$, we sample $N$ rollouts using \cref{eq:sampler} with the current parameters from independent initial noises, obtaining states $\{s_k^{(r)}\}_{r=1}^{N}$ at level $k$, and we noise each of the $M_i$ teacher images of $c_i$ to $\sigma_k$,
\begin{equation}
y_k^{(m)}=(1-\sigma_k)\,\mathcal{E}\big(x_i^{(m)}\big)+\sigma_k\,\epsilon_k^{(m)}, m=1,\dots,M_i,
\label{eq:target}
\end{equation}
where $\epsilon_k^{(m)}$ is drawn independently for each level $k$, image $m$, and iteration.
At each level, the discrepancy between the two sets is measured by
\begin{equation}
\ell_k=\Delta\big(\{s_k^{(r)}\}_{r=1}^{N},\{y_k^{(m)}\}_{m=1}^{M_i}\big),
\label{eq:level_loss}
\end{equation}
where $\Delta$ is a sample estimate of a distribution discrepancy that vanishes only when $p_\theta^k(\cdot\mid c_i)$ and $q^k(\cdot\mid c_i)$ coincide in the representation defined in \cref{sec:supervision}. The training objective sums these losses over the corridor,
\begin{equation}
\mathcal{L}(\theta)=\mathbb{E}_{c}\Big[\sum_{k=1}^{K}\ell_k\Big].
\label{eq:objective}
\end{equation}

Each $\ell_k$ updates only the step producing $s_k$. We evaluate it on $\hat s_k=\mathrm{sg}(s_{k-1})+(\sigma_k-\sigma_{k-1})\,v_\theta(\mathrm{sg}(s_{k-1}),\sigma_{k-1},c)$, where $\mathrm{sg}(\cdot)$ denotes stop-gradient. Thus, $\hat s_k$ equals $s_k$ in value but blocks gradients to earlier rollout steps, yielding
\begin{equation}
\nabla_\theta\mathcal{L}=\mathbb{E}_{c}\Big[\sum_{k=1}^{K}(\sigma_k-\sigma_{k-1})\Big(\frac{\partial v_\theta(s_{k-1},\sigma_{k-1},c)}{\partial\theta}\Big)^{\!\top}\frac{\partial\ell_k}{\partial \hat s_k}\Big].
\label{eq:grad}
\end{equation}
This truncation ignores the dependence of $s_{k-1}$ on $\theta$, paralleling imitation learning's treatment of learner-visited states as fixed during supervision~\cite{dagger}, and avoids backpropagation through the rollout.

\subsection{Distributional Supervision from Data}
\vspace{0.5em}
\label{sec:supervision}
\paragraph{Observation.}
We next consider how teacher images supervise each rollout step.
Diffusion sampling typically proceeds from coarse to fine, with composition emerging early and details refined later~\cite{coarse-to-fine1,coarse-to-fine2}.
We observe a similar pattern in few-step sampling. For example, in the official Qwen-Image-2.1-Turbo sampler, \textbf{half} of the 8 steps begin at high noise levels ($\sigma > 0.9$), yet the early clean-image predictions already reveal the overall composition.
With prompts and initial noise fixed, reducing Qwen-Image-2.1 from 40 to 8 steps without retraining largely preserves composition but causes detail loss, blur, and ghosting (see Appendix).
These observations motivate supervising rollout steps without constraining individual image layouts.

\paragraph{Token bags along the corridor.}
\vspace{-0.5em}
Teacher images and student rollouts are unpaired across generation systems, so SFT's conditional flow matching loss~\cite{flowmatching} cannot supervise rollout states.
Pixel- or latent-space matching also reportedly fails without a feature encoder~\cite{drifting}, while matching against the entire dataset at every loss evaluation is impractical.
We therefore consider matching distributions of patch features from limited image sets, which yield token distributions without requiring spatial correspondence.
As shown in \cref{fig:method}(b), at each corridor level $k$, the $N$ student states $\{\hat s_k^{(r)}\}_{r=1}^{N}$ and the $M_i$ noised teacher states $\{y_k^{(m)}\}_{m=1}^{M_i}$ of prompt $c_i$ are decoded by the frozen VAE decoder $\mathcal{D}$ and passed to a frozen pretrained image encoder $\phi$, termed the \textit{Observer}. 
Their $\ell_2$-normalized intermediate-layer patch tokens are then pooled separately into two token bags:
\begin{equation}
\begin{aligned}
X_k&=\{f_j(\hat s_k^{(r)})\}_{r,j},\quad
Y_k=\{f_j(y_k^{(m)})\}_{m,j},\\
f_j(u)&=
\frac{\phi_j(\mathcal{D}(u))}
{\|\phi_j(\mathcal{D}(u))\|_2},
\end{aligned}
\label{eq:token_bags}
\end{equation}
where $\phi_j(\cdot)$ denotes the $j$-th patch token of the Observer.
The Observer's feature extraction allows each token to encode its patch in the context of the whole image, so the token bags capture both local texture and global semantics.

\paragraph{Feature distribution matching.}
\vspace{-0.5em}
Following~\cite{drifting}, we measure the discrepancy between the two bags with the energy distance (ED)~\cite{ED1,distributional,Varflow}, but without pairing tokens by position. With $A=|X_k|$ and $B=|Y_k|$, the level loss is
\begin{equation}
\begin{aligned}
\ell_k
={}&\frac{2}{AB}
\sum_{a=1}^{A}\sum_{b=1}^{B}
\|X_{k,a}-Y_{k,b}\|_2\\
&-\frac{1}{A(A-1)}
\sum_{a\ne a'}
\|X_{k,a}-X_{k,a'}\|_2\\
&-\frac{1}{B(B-1)}
\sum_{b\ne b'}
\|Y_{k,b}-Y_{k,b'}\|_2,
\end{aligned}
\label{eq:token_ed}
\end{equation}
which serves as $\Delta$ in \cref{eq:level_loss} and unbiasedly estimates the energy distance between generated and teacher token feature distributions. The first term draws generated tokens toward teacher tokens, the second spreads them out to cover the teacher distribution (\cref{fig:method}(c)), and the third is constant in $\theta$. Gradients flow through the frozen $\mathcal{D}$ and $\phi$ to $\hat s_k$ and backpropagate only through the step that produces it.

\begin{figure*}[t]
    \centering
    \includegraphics[width=\textwidth]{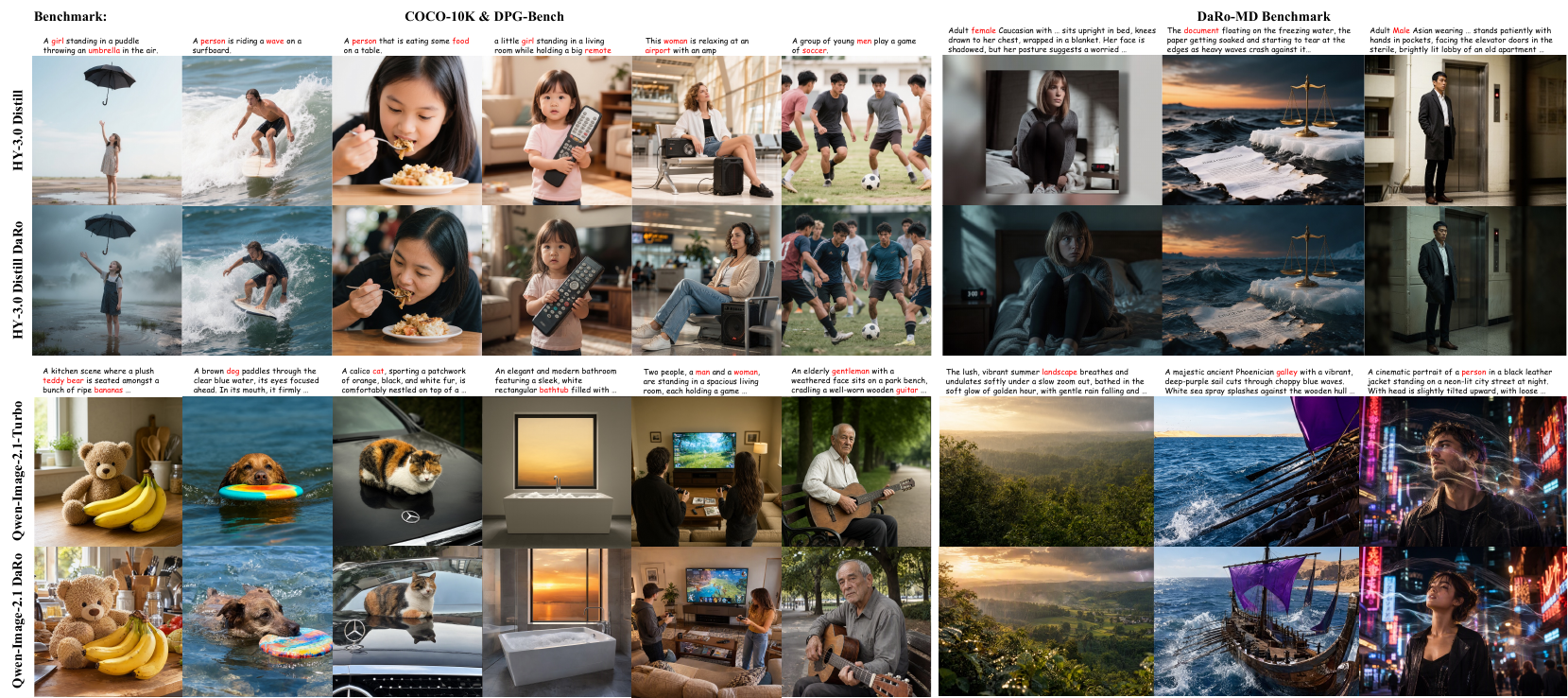}
    \caption{\textbf{Main text-to-image generation results.}
    The top two rows compare HunyuanImage-3.0-Instruct-Distill with HunyuanImage-3.0-Instruct-Distill DaRo, and the bottom two rows compare Qwen-Image-2.1-Turbo with Qwen-Image-2.1 DaRo.
    The first six columns show examples from COCO-10K and DPG-Bench, while the last three show examples from the DaRo-MD Benchmark.
    Each pair presents images from the same prompt, shown above with selected keywords highlighted in red.
    Full results are provided in the Appendix.
    }
    \label{fig:t2i}
\end{figure*}

\section{Experiment Setup}
\label{sec:setup}
\paragraph{Dataset.}
We curate the DaRo Multi-Distribution Dataset (\textbf{DaRo-MD}) to assess DaRo's capacity to learn diverse target distributions.
DaRo-MD comprises data generated by four proprietary models, GPT-Image-2.0 (200K), Midjourney (20K), GPT-Image-2.5 (20K), and Nano Banana Pro (20K), and the open-source Qwen-Image-2.1 (100K).
GPT-Image-2.0 and Qwen-Image-2.1 serve as the primary training sets for evaluating distribution matching, while the remaining datasets assess DaRo's transferability across target distributions.
Each sample consists of a prompt and $M_i$ corresponding teacher-generated images with varied compositions, providing within-prompt diversity to support generalization in marginal matching.
We set $M_i=4$ in \cref{eq:dataset} and sample $N=4$ rollouts during training.

\paragraph{Evaluation.}
\vspace{-0.5em}
Following~\cite{dmd2}, we conduct evaluation on COCO-10K~\cite{coco10k} with one image per caption and on DPG-Bench~\cite{ella} with four images for each of 1,065 prompts.
We report FID~\cite{fid}, CMMD~\cite{CMMD}, HPSv3~\cite{hpsv3}, DPG score~\cite{ella}, CLIP~\cite{clip}, DINOv3~\cite{dinov3}, and SigLIP~\cite{siglip}, together with a human preference study.
On COCO-10K, FID and CMMD assess similarity to real-image distributions, and HPSv3 measures visual quality. 
On DPG-Bench, DPG and CLIP scores measure fine-grained prompt adherence and overall text--image alignment, respectively.
DINOv3 and SigLIP compare generated and teacher feature distributions. 
Details of the human preference evaluation are provided in the User Study section of Appendix.
Together, these metrics cover distributional realism, visual quality, semantic adherence, and distributional proximity to the target data.

\paragraph{Implementation.}
\vspace{-0.5em}
Our main experiments cover Hunyuan-Image-3.0~\cite{hunyuan}, the Qwen-Image~\cite{qwenimage} series (Qwen-Image and latest Qwen-Image-2.1), and the Z-Image~\cite{zimage} series, all of which are fine-tuned with full-parameter updates for a single epoch.
During training, each student rollout consists of 8 sampling steps with a CFG scale of 1.
To avoid circular evaluation, where a model is assessed using the representation that supervises it, we use a frozen DINOv2~\cite{dinov2} as the Observer, taking its sixth transformer block's output as the feature representation. The Observer is distinct from the evaluation encoders.
Additional results on other base models, the model-specific timestep schedules, and a further discussion of alternative Observer designs are provided in the Appendix.

\newcommand{\tgroup}[2]{\multirow{#1}{*}{\rotatebox[origin=c]{90}{\scriptsize\textit{#2}}}}
\begin{table*}[t]
    \centering
    \scriptsize
    \setlength{\tabcolsep}{3pt}
    \renewcommand{\arraystretch}{0.95}
    \caption{\textbf{Main text-to-image generation results.}
    FID, CMMD, and HPSv3 are evaluated on COCO-2014 val 10K; DPG, CLIP score, and DINO/SigLIP feature similarity to teacher images are evaluated on DPG-Bench.
    Within each family, \textbf{bold} and \underline{underline} mark the best and second-best results, respectively. DaRo consistently improves generation quality and target distribution alignment across backbones.}

    \begin{tabular*}{\textwidth}{
        @{\extracolsep{\fill}} c l c c c ccc cccc c @{}
    }
        \toprule[1pt]

        &
        \multirow{2}{*}{Model}
        & \multirow{2}{*}{Steps}
        & \multirow{2}{*}{\shortstack{Model\\size, B}}
        & \multirow{2}{*}{\shortstack{Train\\Efficiency $\uparrow$}}
        & FID $\downarrow$
        & CMMD $\downarrow$
        & HPSv3 $\uparrow$
        & DPG $\uparrow$
        & CLIP $\uparrow$
        & DINO $\uparrow$
        & SigLIP $\uparrow$
        & \multirow{2}{*}{\shortstack{Human\\Preference $\uparrow$}} \\

        & & & &
        & \multicolumn{3}{c}{COCO-2014 val 10K\cite{dmd2}}
        & \multicolumn{4}{c}{DPG-Bench\cite{ella}}
        & \\

        \cmidrule(lr){2-2}
        \cmidrule(lr){3-5}
        \cmidrule(lr){6-8}
        \cmidrule(lr){9-12}
        \cmidrule(lr){13-13}

        \tgroup{3}{HY-3.0}
        & HY-3.0-Instruct-Distil\textsuperscript{*}
        & 8 & 80 & --
        & \underline{28.25} & \underline{11.01} & \underline{10.43} & \underline{85.41} & \underline{29.51} & \underline{66.75} & \underline{82.61} & \underline{54.7} \\
        & HY-3.0-Instruct-Distil-SFT
        & 8 & 80 & 0.07
        & 42.58 & 13.23 & 8.44 & 77.31 & 28.72
        & 53.91 & 79.30 & -- \\
        & \textbf{HY-3.0-Instruct-Distil-DaRo}
        & 8 & 80 & 0.04
        & \textbf{24.41} & \textbf{9.09} & \textbf{12.06} & \textbf{87.23}
        & \textbf{30.00} & \textbf{71.18} & \textbf{86.57} & \textbf{64.9} \\

        \midrule

        \tgroup{10}{Qwen-Image Series}
        & Qwen-Image
        & 50 & 20 & --
        & \underline{31.59} & 10.15 & \underline{11.76} & \textbf{88.60}
        & \underline{30.11} & 68.66 & 85.37 & \underline{49.7} \\
        & Qwen-Image-DMD2\cite{dmd2}
        & 8 & 20 & 0.05
        & 35.47 & \underline{9.73} & 11.37 & 86.81 & \textbf{30.24} & \underline{71.13} & \underline{88.14} & 34.4 \\
        & Qwen-Image-FD-loss\cite{fd-loss}
        & 8 & 20 & 0.47
        & 60.64 & 14.20 & 6.71 & 70.52 & 27.73 & 55.34 & 76.84 & 17.0 \\
        & \textbf{Qwen-Image-DaRo}
        & 8 & 20 & 0.10
        & \textbf{30.92} & \textbf{9.11} & \textbf{12.58} & \underline{87.56}
        & 29.56 & \textbf{79.79} & \textbf{90.72} & \textbf{57.7} \\

        \cdashline{2-13}[1pt/2pt]

        & Qwen-Image-2.1 (ref)
        & 40 & 7 & 1.00\textsuperscript{a}
        & \underline{17.59} & 6.65 & 10.39 & 84.35 & 29.87
        & 100\textsuperscript{b} & 100\textsuperscript{b} & \underline{60.3} \\
        & Qwen-Image-2.1-Turbo
        & 8 & 7 & --
        & 26.63 & 7.68 & \underline{11.23} & 83.49 & 29.82
        & \underline{83.69} & \underline{92.45} & 56.0 \\
        & Qwen-Image-2.1-DMD2\cite{dmd2}
        & 8 & 7 & 0.05
        & 22.15 & 6.82 & 11.24 & \underline{85.25} & 29.92
        & 77.19 & 90.14 & -- \\
        & Qwen-Image-2.1-FD-loss\cite{fd-loss}
        & 8 & 7 & 1.09
        & 18.13 & \textbf{5.59} & 9.05 & 84.41 & \underline{29.93}
        & 82.81 & 92.01 & 43.7 \\
        & \textbf{Qwen-Image-2.1-DaRo}
        & 8 & 7 & 0.18
        & \textbf{17.04} & \underline{5.93} & 10.45 & 84.43 & \textbf{30.30}
        & \textbf{88.34} & \textbf{94.97} & 58.6 \\
        & \textbf{Qwen-Image-2.1-Turbo-DaRo}
        & 8 & 7 & 0.18
        & 24.72 & 6.09 & \textbf{11.84} & \textbf{85.40} & 29.36
        & 82.79 & 91.96 & \textbf{74.7} \\

        \midrule

        \tgroup{7}{Z-Image}
        & Z-Image
        & 50 & 6 & --
        & \textbf{15.81} & 6.33 & 10.52 & \underline{86.81}
        & \underline{30.12} & 64.88 & 81.62 & 47.4 \\
        & Z-Image-Turbo
        & 8 & 6 & --
        & 27.65 & 7.40 & \underline{11.33} & 84.00 & 29.51
        & 66.39 & 82.84 & -- \\
        & Z-Image-DMD2\cite{dmd2}
        & 8 & 6 & 0.09
        & 31.77 & 7.79 & 9.12 & 84.31 & 29.93 & 67.57 & 85.71 & 27.7 \\
        & Z-Image-FD-loss\cite{fd-loss}
        & 8 & 6 & 0.71
        & 29.41 & 8.16 & 7.85 & 80.65 & 29.20 & 55.44 & 79.39 & 26.2 \\
        & Z-Image-Turbo-OPSD\cite{dopsd}
        & 8 & 6 & 0.43
        & 24.79 & 6.84 & 10.53 & 84.12 & \textbf{30.29} & 66.39 & 84.75 & \underline{56.7} \\
        & \textbf{Z-Image-DaRo}
        & 8 & 6 & 0.25
        & \underline{16.23} & \underline{6.28} & 11.21 & \textbf{87.10} & 30.05 & \underline{70.60} & \underline{86.07} & 47.7 \\
        & \textbf{Z-Image-Turbo-DaRo}
        & 8 & 6 & 0.25
        & 24.19 & \textbf{5.79} & \textbf{12.27} & 85.14 & 29.38 & \textbf{71.16} & \textbf{88.14} & \textbf{73.0} \\

        \bottomrule[1pt]
    \end{tabular*}

    \begin{minipage}{\textwidth}
        \footnotesize
        \textsuperscript{*}HY-3.0-Instruct-Distil denotes HunyuanImage-3.0-Instruct-Distil.
        \textsuperscript{a}We set the training efficiency of full-parameter SFT on Qwen-Image-2.1 to $1$ and report the training efficiency of each other model and method as a ratio to this baseline.
        \textsuperscript{b}For Qwen-Image-2.1, the teacher images are generated by the base model itself, so its DINO and SigLIP feature similarities are 100 and are excluded from ranking.
    \end{minipage}
    \label{tab:t2i}
\end{table*}

\section{Results}
\subsection{Main T2I Results}
\paragraph{Adaptation across backbones.}
We apply DaRo to three model families: the HY-3.0 (HunyuanImage-3.0-Instruct-Distil), the Qwen-Image series (Qwen-Image and Qwen-Image-2.1), and the Z-Image series. We compare it with the official few-step checkpoints, SFT, DMD2~\cite{dmd2}, FD-loss~\cite{fd-loss}, and OPSD~\cite{dopsd}, all using the same 8-step budget. 
All models except the Qwen-Image-2.1 series are supervised by the GPT-Image-2.0 subset of DaRo-MD. The Qwen-Image-2.1 series uses a subset generated by its own base model, yielding reference DINO and SigLIP similarities of 100 by construction.
As shown in \cref{tab:t2i}, DaRo achieves the highest DINO and SigLIP similarity to teacher images in every family, indicating closer alignment with the target distribution without sacrificing quality.
With only 8 sampling steps, DaRo consistently improves FID and HPSv3 over the official few-step models and matches or surpasses the multi-step base models in FID, while keeping prompt adherence on DPG-Bench comparable. 
In contrast, SFT and FD-loss trained on the same data degrade noticeably on most metrics.
\cref{fig:t2i} shows these trends qualitatively on HY-3.0 and Qwen-Image-2.1: on both the COCO-10K/DPG-Bench prompts and the DaRo-MD Benchmark, DaRo produces richer lighting, more natural textures, and more cinematic compositions than its few-step counterparts while preserving the content specified in the prompt.

\colorlet{worse}{red!70!black}
\colorlet{better}{gray}
\newcommand{\dv}[3]{#1\textsubscript{\textcolor{#2}{#3}}}
\newcommand{\worst}[1]{\cellcolor{worse!15}#1}

\begin{table}[t]
\centering
\scriptsize
\setlength{\tabcolsep}{0pt}
\renewcommand{\arraystretch}{1.1}
\caption{\textbf{Sample diversity and mode coverage.}
All methods share four seeds per prompt. DMD2 and DaRo start from Base, and +RL applies GRPO to Turbo.
DINO-Div, CLIP-Div, and LPIPS average pairwise distances. Vendi represents effective samples (range from 1 to 4).
Cov.\ measures Base coverage, and Coll.\ counts prompts with collisions.
Metrics are reported as percentages except Vendi. Subscripts show relative changes from Base, with decreases in red and improves in gray.}

\begin{tabular*}{\columnwidth}{
    @{\extracolsep{\fill}} l *{7}{c} @{}
}
    \toprule[1pt]

    \multirow{2}{*}{Method}
    & \multirow{2}{*}{Steps}
    & \multicolumn{4}{c}{Sample Diversity}
    & \multicolumn{2}{c}{Collapse} \\

    \cmidrule(lr){3-6}
    \cmidrule(lr){7-8}

    & & DINO-Div\,$\uparrow$
    & CLIP-Div\,$\uparrow$
    & LPIPS\,$\uparrow$
    & Vendi\,$\uparrow$
    & Cov.\,$\uparrow$
    & Coll.\,$\downarrow$ \\

    \midrule

    \multicolumn{8}{@{}l@{}}{
        \textit{COCO-2014 val (200 prompts $\times$ 4 seeds)}
    } \\
    Base (ref)
    & 40 & 38.42 & 18.20 & 64.81 & 2.42 & ref & 0.00 \\
    \hspace{0.5em}+DMD2~\cite{dmd2}
    & 8 & \dv{35.74}{worse}{$-$7.0\%}
        & \dv{16.35}{worse}{$-$10.2\%}
        & \dv{64.88}{better}{$+$0.1\%}
        & \dv{2.32}{worse}{$-$4.0\%}
        & \worst{64.25} & 1.00 \\
    \hspace{0.5em}\textbf{+DaRo}
    & 8 & \dv{37.65}{worse}{$-$2.0\%}
        & \dv{17.59}{worse}{$-$3.4\%}
        & \dv{61.56}{worse}{$-$5.0\%}
        & \dv{2.40}{worse}{$-$0.6\%}
        & 85.75 & 0.00 \\
    Turbo
    & 8 & \dv{29.93}{worse}{$-$22.1\%}
        & \dv{14.45}{worse}{$-$20.6\%}
        & \dv{60.00}{worse}{$-$7.4\%}
        & \dv{2.10}{worse}{$-$13.1\%}
        & 71.88 & \worst{4.50} \\
    \hspace{0.5em}+RL~\cite{flow-grpo}
    & 8 & \dv{15.17}{worse}{$-$60.5\%}
        & \dv{10.54}{worse}{$-$42.1\%}
        & \dv{49.70}{worse}{$-$23.3\%}
        & \dv{1.59}{worse}{$-$34.3\%}
        & 65.38 & 1.50 \\

    \midrule

    \multicolumn{8}{@{}l@{}}{
        \textit{DPG-Bench (300 prompts $\times$ 4 seeds)}
    } \\
    Base (ref)
    & 40 & 20.61 & 10.02 & 55.62 & 1.79 & ref & 11.67 \\
    \hspace{0.5em}+DMD2~\cite{dmd2}
    & 8 & \dv{20.86}{better}{$+$1.2\%}
        & \dv{10.09}{better}{$+$0.7\%}
        & \dv{59.88}{better}{$+$7.7\%}
        & \dv{1.80}{better}{$+$0.4\%}
        & \worst{53.67} & 10.33 \\
    \hspace{0.5em}\textbf{+DaRo}
    & 8 & \dv{20.87}{better}{$+$1.3\%}
        & \dv{10.07}{better}{$+$0.5\%}
        & \dv{53.84}{worse}{$-$3.2\%}
        & \dv{1.81}{better}{$+$0.7\%}
        & 86.50 & 11.33 \\
    Turbo
    & 8 & \dv{15.31}{worse}{$-$25.7\%}
        & \dv{7.67}{worse}{$-$23.5\%}
        & \dv{50.26}{worse}{$-$9.6\%}
        & \dv{1.59}{worse}{$-$11.1\%}
        & 66.08 & \worst{28.33} \\
    \hspace{0.5em}+RL~\cite{flow-grpo}
    & 8 & \dv{9.60}{worse}{$-$53.4\%}
        & \dv{6.90}{worse}{$-$31.1\%}
        & \dv{47.18}{worse}{$-$15.2\%}
        & \dv{1.39}{worse}{$-$22.3\%}
        & 65.92 & 19.67 \\
    \bottomrule[1pt]
\end{tabular*}
\label{tab:diversity}
\end{table}

\begin{figure*}[t]
    \centering
    \includegraphics[width=\textwidth]{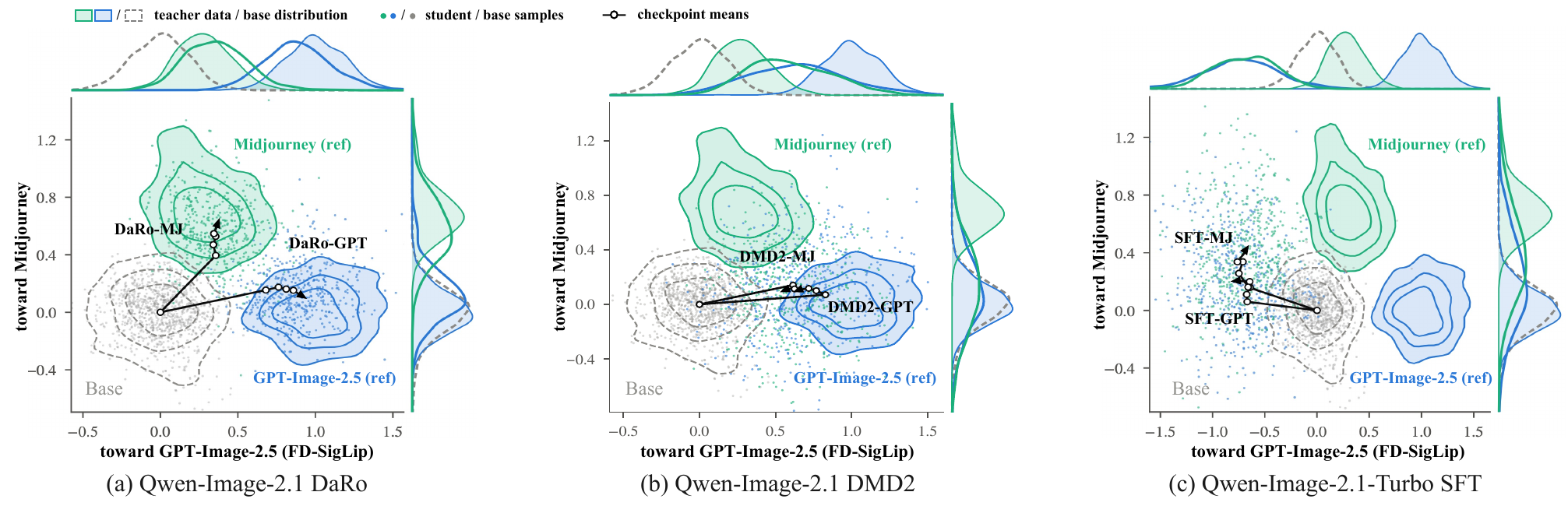}
    \vspace{-1.5em}
    \caption{\textbf{Feature distribution shifts across training methods.}
    Models share a base initialization and are trained separately on the Midjourney and GPT-Image-2.5 subsets of DaRo-MD. SigLIP features are projected onto teacher directions from the base mean, with GPT-Image-2.5 on the horizontal axis and Midjourney on the vertical axis. Shaded contours denote teacher densities (blue and green, respectively), dashed gray contours denote the base, dots show student samples, and black trajectories trace checkpoint means.
    \textbf{(a)} DaRo aligns each student into its own teacher region, adapting to the specific target.
    \textbf{(b)} DMD2 follows similar trajectories between the targets under teacher-model supervision.
    \textbf{(c)} Turbo-SFT shifts away from both targets, with samples dispersed outside the teacher contours.}
    \label{fig:draw_2d}
\end{figure*}

\vspace{-0.5em}
\paragraph{Distribution shifts during training.}
\label{sec:distribution_shift}
To examine how each method moves the generated distribution, we train the same base model separately on the Midjourney and GPT-Image-2.5 subsets of DaRo-MD and track the student's FD-SigLIP features (\cref{fig:draw_2d}). 
Under DaRo, the two students move in clearly different directions and each settles inside its own teacher distribution, demonstrating target-specific adaptation;
DMD2 also shifts the student distribution away from the base distribution and toward a region associated with higher image quality. However, the two trajectories nearly overlap and end in the same region between the two targets. In other words, the shift is coupled and barely changes when the reference dataset is swapped. We believe the cause is that DMD2's distribution matching signal comes from \textbf{the base model itself}, whose frozen score serves as the ``real'' distribution. The additional GAN loss on reference images is too weak to pull the student toward a specific teacher;
Direct SFT on the Turbo model is worse still: rather than approaching either teacher, the student drifts in the opposite direction and its samples scatter outside both teacher contours. This suggests that the few-step model collapses under naive fine-tuning.

\begin{figure}[t]
    \centering
    \includegraphics[width=\columnwidth]{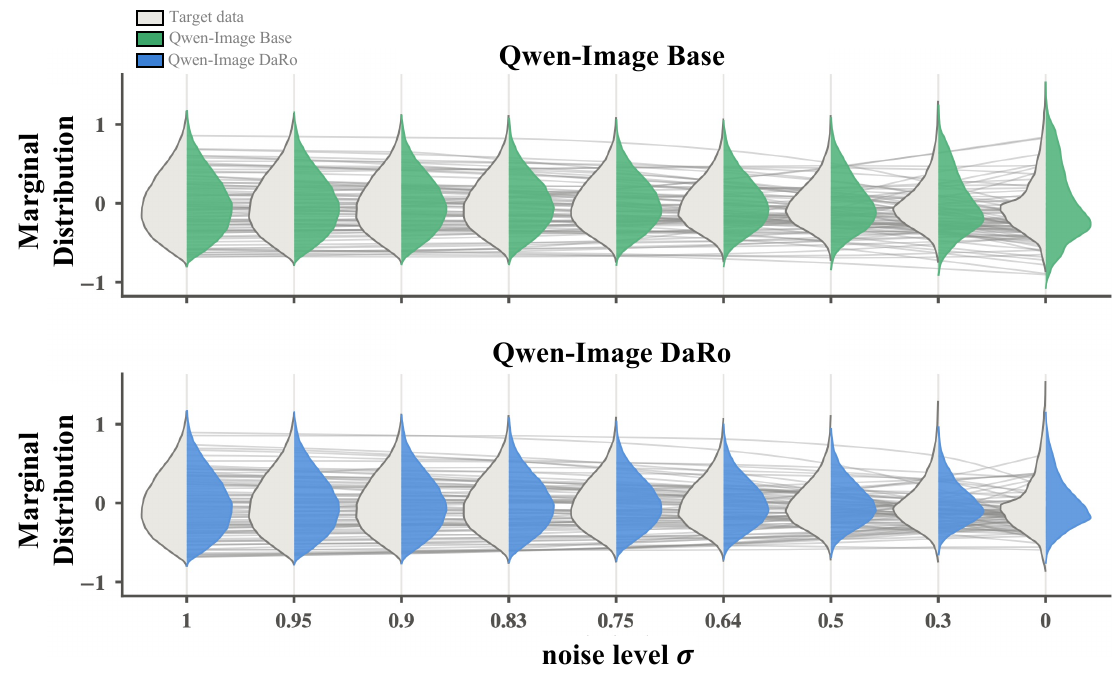}
    \caption{\textbf{Distribution corridor along the rollout.}
    Split violins compare the marginal distributions at each noise level $\sigma$ for forward-noised targets (gray, left) and rollout states (right) from Qwen-Image Base (green, top) and DaRo (blue, bottom). Thin curves trace individual trajectories. 
    DaRo improves marginal alignment, most visibly at low noise.
    }
    \label{fig:corridor}
\end{figure}

Taking Qwen-Image as an example, we illustrate how alignment evolves across denoising steps in \cref{fig:corridor}.
Both models' marginals are close to the forward-noised target at high noise. As the target marginals narrow, the base model's remain broader and peak lower, especially at low noise. DaRo better tracks the target's spread and mode by matching marginals at each noise level without pairing trajectories with individual reference samples.

\begin{figure}[t]
    \centering
    \includegraphics[width=\columnwidth]{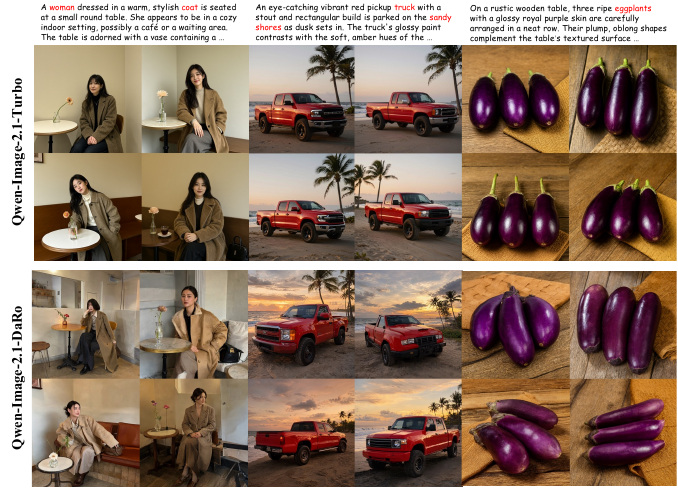}
    \caption{\textbf{Generation diversity on DPG-Bench.}
    The official Qwen-Image-2.1-Turbo (top) and Qwen-Image-2.1-DaRo (bottom) use four matched random seeds per prompt.
    DaRo yields greater variation in subject pose, camera viewpoint, and object arrangement while preserving key prompt-specified attributes.}
    \label{fig:diversity}
\end{figure}

\subsection{Generation Diversity and Mode Collapse}
Few-step models can repeat compositions across seeds or miss base modes despite high pairwise diversity. 
We therefore evaluate whether DaRo preserves both within-prompt diversity and coverage of the base model's distribution.

\vspace{-0.5em}
\paragraph{Evaluation setup.}
We compare 40-step Qwen-Image-2.1 (Base) with four 8-step variants: DMD2~\cite{dmd2} and DaRo trained from Base, official Turbo, and Turbo tuned with GRPO~\cite{flow-grpo}. We generate four images per prompt using matched seeds across methods on 200 COCO-2014 validation captions~\cite{coco10k} and 300 DPG-Bench prompts~\cite{ella}. Within each prompt, DINO-Div and CLIP-Div average pairwise cosine distances in DINOv3~\cite{dinov3} and CLIP~\cite{clip} feature space, respectively, while LPIPS~\cite{LPIPS} averages pairwise perceptual distances. Vendi~\cite{Vendi} estimates the effective sample count in DINOv3 space ($[1,4]$). 
Coverage~\cite{coverage} averages per-prompt fractions of Base neighborhoods hit by method samples (DINOv3 nearest-neighbor radii within Base). Collapse is the fraction of prompts with any generated pair above $0.95$ DINOv3 cosine similarity.

\vspace{-0.5em}
\paragraph{Diversity and coverage.}
As shown in \cref{tab:diversity}, Turbo reduces generation diversity (DINO-Div and CLIP-Div) by roughly 20\%--25\% relative to Base across the two benchmarks and has the highest collapse rates, reaching 4.5\% even on COCO, where prompts are relatively simple.
Applying GRPO to Turbo further reduces diversity despite fewer collisions, bringing the effective sample count to about 1.5 on both benchmarks. 
On DPG-Bench, \cref{fig:diversity} shows that DaRo produces greater variation in pose, viewpoint, and object arrangement across matched seeds than the official Turbo model.
DMD2 exceeds Base on all four DPG-Bench diversity metrics, yet has the lowest Base coverage on both benchmarks. Qualitatively, its outputs deviate from Base, with outright generation failures in some cases.
Its results show that within-prompt diversity alone does not establish coverage of Base modes. By contrast, DaRo keeps all four diversity scores within 5\% of Base on both benchmarks and attains the highest coverage among the 8-step variants, with collision rates at or below those of Base.

\subsection{Ablations}
\begin{figure}[t]
    \centering
    \includegraphics[width=\columnwidth]{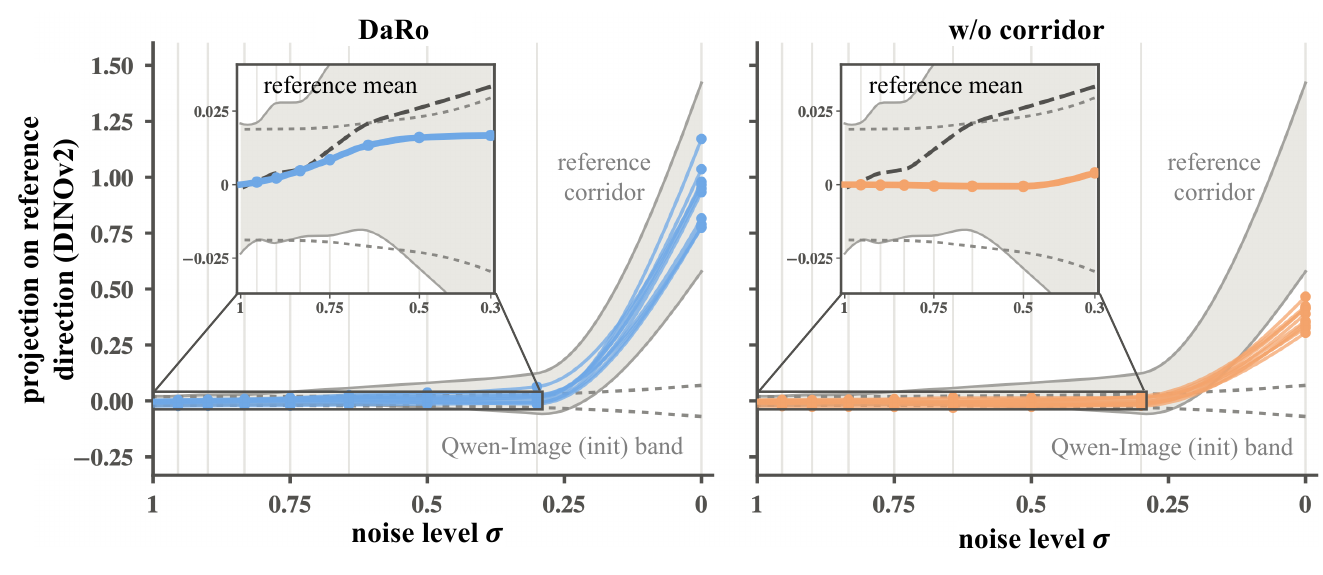}
    \caption{\textbf{Distribution corridor ablation.}
    In the DINOv2 projection, DaRo (left) approaches the target corridor before denoising ends. With terminal supervision and full-rollout backpropagation (right), intermediate states remain near initialization and final states fall below the corridor.}
    \label{fig:corridor_ablation}
\end{figure}

\paragraph{Distribution corridor.}
To test the distribution corridor, we replace per-level marginal supervision with a final-image loss backpropagated through all eight sampling steps.
As shown in \cref{fig:corridor_ablation} (still Qwen-Image), this variant's intermediate states stay near initialization, and its final states fall below the reference corridor.
With the corridor, the states move toward the reference from the intermediate levels and end inside it.
\cref{tab:ablation} confirms this gap: removing the corridor halves the recovered shift (62.73\% to 32.80\%), raises FD$_{\text{SigLIP2}}$ and CMMD, and lowers HPSv3 and DPG. Supervising every rollout state therefore gives a much more effective signal than a terminal loss, even though the latter propagates gradients through the full rollout.

\begin{table}[t]
    \centering
    \scriptsize
    \setlength{\tabcolsep}{0pt}
    \renewcommand{\arraystretch}{0.95}
    \caption{\textbf{Ablations of DaRo.}
    FD$_{\text{SigLIP2}}$, CMMD, Gap, and HPSv3 use DaRo-MD benchmark and DPG uses DPG-Bench.
    The no-corridor variant backpropagates the terminal loss through all eight steps. Self uses 40-step base outputs as references.
    Gap is the recovered fraction of the base-to-reference mean shift in SigLIP2 space.
    The (b) uses source-matched held-out references.}
    \begin{tabular*}{\columnwidth}{
        @{\extracolsep{\fill}} l c ccc cc @{}
    }
        \toprule[1pt]
        Method & Data
        & FD$_{\text{SigLIP2}}$\,$\downarrow$
        & CMMD\,$\downarrow$
        & Gap\,$\uparrow$
        & HPSv3\,$\uparrow$
        & DPG\,$\uparrow$ \\
        \midrule

        \multicolumn{7}{@{}l}{\textit{(a) Components, vs.\ GPT-Image-2.0}} \\
        Base (40 steps)   & --      & 26.76 & \underline{13.50} & 0\textsuperscript{*} & 8.58 & \underline{85.47} \\
        Init (8 steps)    & --      & 27.50 & 16.03 & 16.41 & 8.49 & 82.10 \\
        \textbf{DaRo}     & GPT-2.0 & \underline{21.72} & 13.52 & 62.73 & \underline{9.70} & \textbf{85.68} \\
        \quad w/o corridor   & GPT-2.0 & 25.74 & 15.58 & 32.80 & 8.89 & 84.63 \\
        \quad w/o ref.\ data & Self    & 26.27 & 16.87 & 11.44 & 8.84 & 84.78 \\

        \midrule
        \multicolumn{7}{@{}l}{\textit{(b) Data source, vs.\ same-source held-out set}} \\
        \textbf{DaRo} & GPT-2.5 & 23.21 & 14.23 & \underline{65.11} & \textbf{9.93} & 84.32 \\
        \textbf{DaRo} & MJ      & \textbf{19.46} & \textbf{11.69} & \textbf{70.50} & 8.88 & 85.36 \\
        \bottomrule[1pt]
    \end{tabular*}

    \vspace{0.3em}
    \begin{minipage}{\columnwidth}
        \footnotesize
        \textsuperscript{*}Base serves as the starting point of the shift, so its Gap is 0 by definition.
    \end{minipage}
    \label{tab:ablation}
\end{table}

\paragraph{Reference data.}
We further analyze how different reference distributions affect DaRo to verify whether it derives supervision from the data.
As shown in \cref{tab:ablation}(a), when the GPT-Image-2.0 reference data are replaced with the base model's own outputs (Self), the small Gap indicates that the generated distribution shifts little toward GPT-Image-2.0. FD$_{\text{SigLIP2}}$ and HPSv3 also remain at base-model levels. This suggests that DaRo's gains over the base model depend on the reference data and are difficult to obtain through the training procedure alone.
Training instead on GPT-Image-2.5 or Midjourney data (\cref{tab:ablation}(b)) shifts the generated distribution toward the corresponding held-out reference set, while DPG remains around 85. This aligns with DaRo's target-specific adaptation in \cref{fig:draw_2d}.

\section{Conclusion}
We presented DaRo, a post-training method that learns directly from unpaired target images without requiring teacher scores, intermediate states, or sample correspondence. Along the rollout, DaRo aligns student state distributions with forward-noised reference data at each noise level using the energy distance over patch-token features from a frozen Observer. Across HunyuanImage-3.0, Qwen-Image, and Z-Image, DaRo consistently improves visual quality and target distribution alignment in few-step sampling, while preserving sample diversity and mode coverage better than existing few-step distillation methods. Ablation studies confirm that both the distribution corridor and the choice of reference data are essential to these gains. Further discussion of DaRo's limitations and future work is provided in the Appendix.

{
    \small
    \bibliographystyle{ieeenat_fullname}
    \bibliography{main}
}

\clearpage
\appendix
\twocolumn[
    \centering
    \Large\textbf{The True Teacher Is Data: Matching Diffusion Rollouts to Data Distributions}\par
    \vspace{1.0em}
]

{\setlength{\stripsep}{0pt}
\setlength{\belowcaptionskip}{14pt}
\begin{strip}
    \centering
    \includegraphics[width=\textwidth]{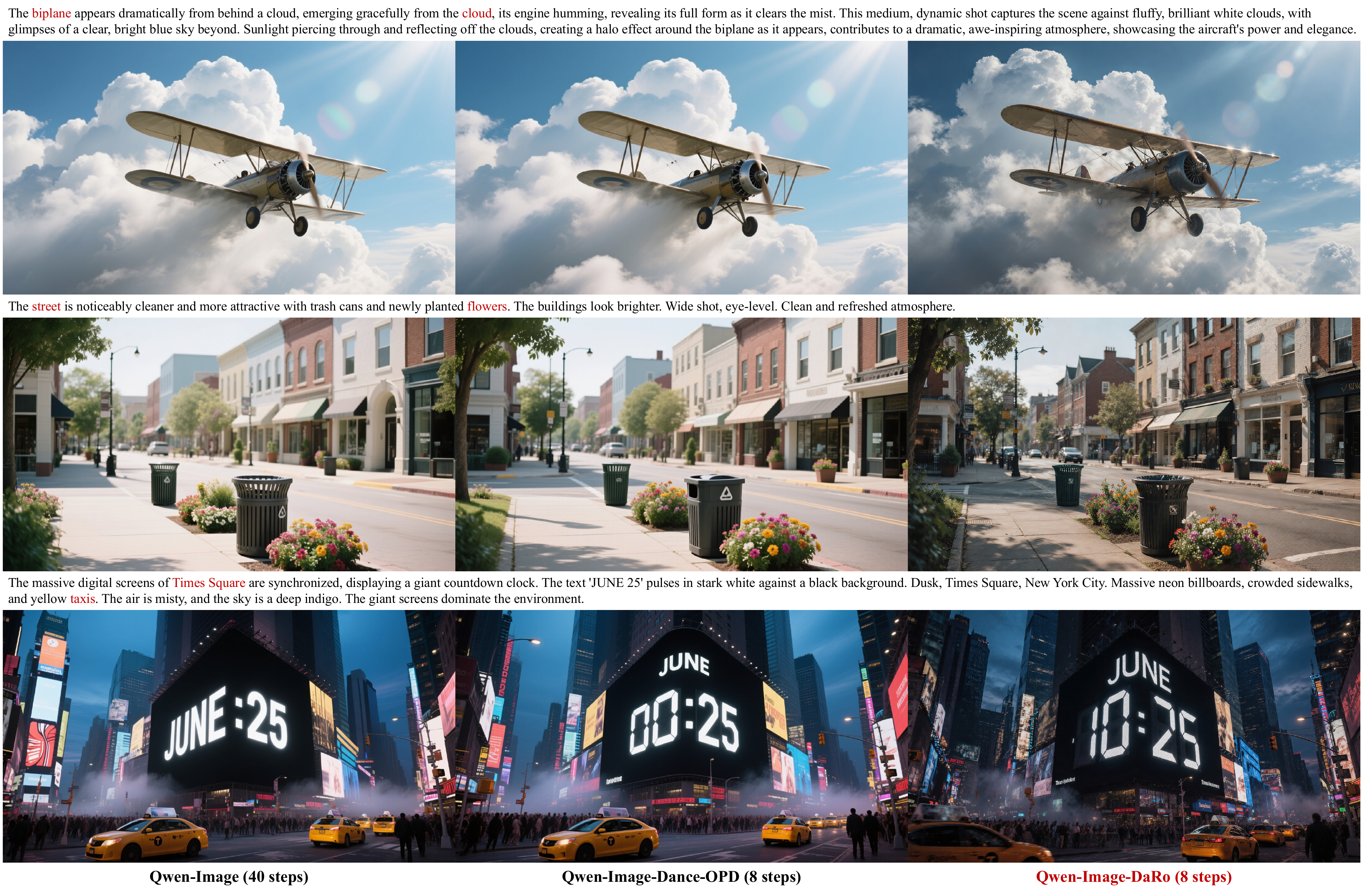}
    \captionsetup{hypcap=false}
    \captionof{figure}{
    \textbf{Beyond the base model.}
    From left to right, the columns show Qwen-Image (50 steps), Qwen-Image-Dance-OPD (8 steps), and Qwen-Image-DaRo (8 steps).
    Each row uses the same prompt across all three models, with selected keywords highlighted in red.
    Dance-OPD largely preserves the base model's compositions and visual appearance at 8 steps.
    However, DaRo surpasses the base model's generative capabilities by producing images outside the base model's output distribution.
    }
    \label{fig:byd}
\end{strip}}

\begin{figure*}[t]
    \centering
    \includegraphics[width=\textwidth]{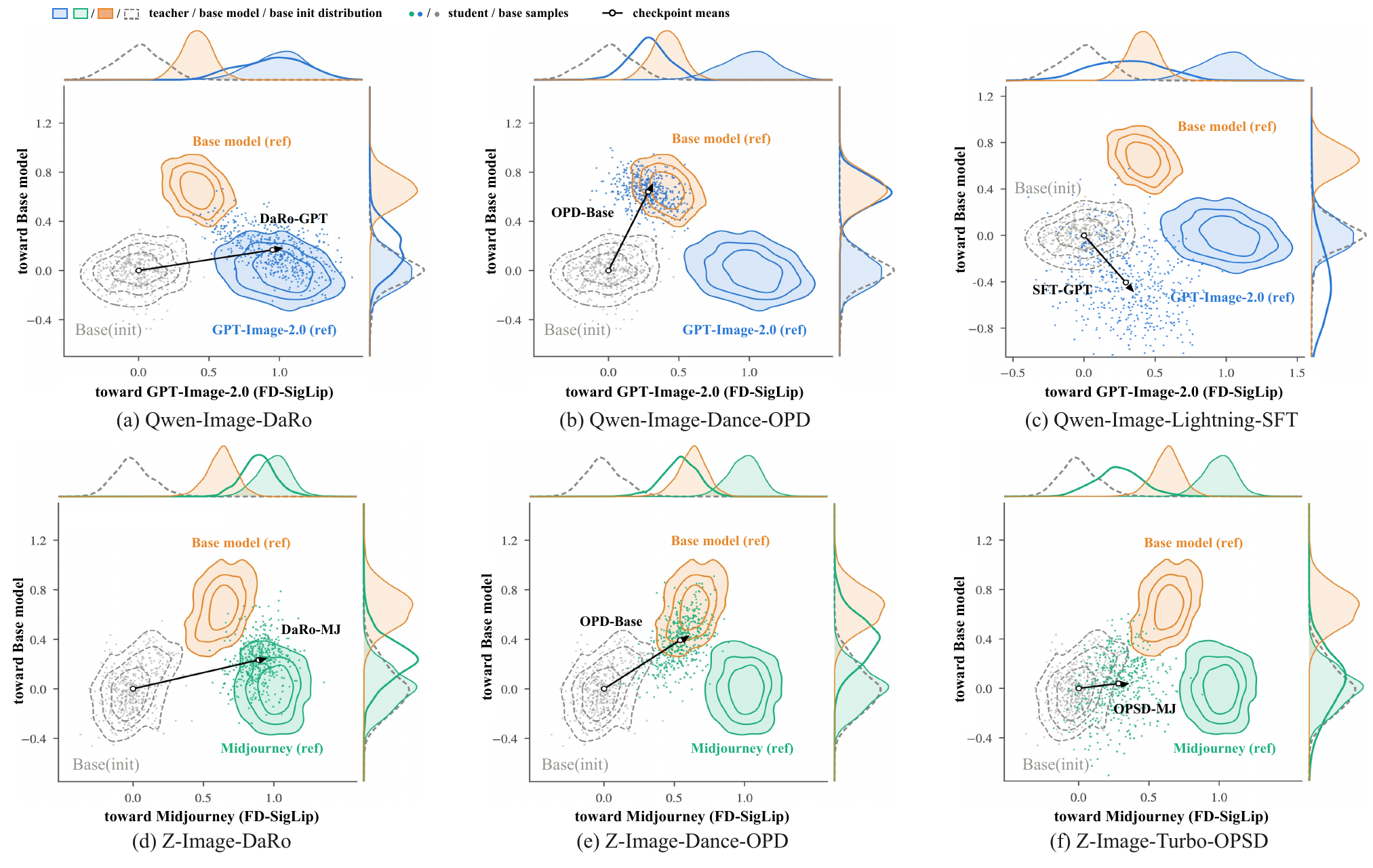}
    \caption{\textbf{Feature distribution shifts from Qwen-Image and Z-Image.}
    SigLIP features are projected from the initialization mean toward GPT-Image-2.0 or Midjourney (horizontal, blue or green) and the original Qwen-Image or Z-Image base model (vertical, orange). Dashed gray contours denote the 8-step initialization.
    \textbf{(a)} DaRo shifts toward GPT-Image-2.0, with substantial overlap with its reference region.
    \textbf{(b)} Dance-OPD shifts toward its base-model teacher, with samples clustering near the teacher's mean.
    \textbf{(c)} Lightning-SFT samples lie mostly outside both reference regions.
    \textbf{(d)--(f)} Corresponding results for Z-Image, with DaRo coordinates in (d) shifted 60\% of the way toward the MJ mean for visualization.
    }
    \label{fig:draw_2d_app}
\end{figure*}

\section{Extended discussion}
We extend the discussion in \cref{sec:supervision} and \cref{sec:distribution_shift}. Firstly, we show how external teacher images can move DaRo beyond the base model's output distribution and test when discriminator-based supervision leads to shortcuts.
We then quantify layout stability at fewer steps and derive how token distribution matching can lead to image distribution alignment.
Finally, we consider alternative Observer designs.

\subsection{Beyond base-model supervision}
Still taking the Qwen-Image as an example, we first present how DaRo moves beyond the base model in few-step generation.
In \cref{fig:byd}, it is obvious that Dance-OPD largely reproduces the compositions and visual appearance of the 50-step base model in 8 steps.
However, unlike conventional OPD methods, DaRo goes beyond the base model's typical outputs by learning directly from external teacher images.
This is visible in the more textured clouds around the biplane and the finer surface details in the street scene, both of which are difficult for the earlier version of Qwen-Image to generate.
In these examples, DaRo retains the overall composition while changing how fine details are rendered.

\cref{fig:draw_2d_app} further illustrates the distribution shifts in SigLIP feature space. The projection is centered at the mean of the 8-step initialization, with one axis pointing toward the GPT-Image-2.0 reference mean and the other toward the original 50-step Qwen-Image reference mean.
For each method, we report sample distributions and their means only at \textbf{initialization} and at the \textbf{final} checkpoint.
In \cref{fig:draw_2d_app} (a--c), DaRo shifts toward its target distribution, exhibiting substantial overlap with the GPT-Image-2.0 reference region. Dance-OPD requires teacher predictions at intermediate denoising states, which are unavailable in the black-box setting. It therefore uses Qwen-Image as its teacher, with its outputs clustering near the base-model reference.
Lightning-SFT is trained on GPT-Image-2.0 images, yet most of its samples fall outside both reference regions.
This highlights the difficulty of adapting a few-step model to a target distribution \textbf{through direct SFT}.
Although DaRo and Lightning-SFT share the same source of teacher images, the stronger alignment achieved by DaRo highlights the effectiveness of matching feature distributions at each rollout step.
For Z-Image (\cref{fig:draw_2d_app}, d--f), we observe similar trends, though some discrepancies with the reference distribution remain, potentially reflecting the substantial base-to-reference distribution gap.

\subsection{Discriminator shortcuts}
As discussed in Related Work, a discriminator may exploit a small set of cues to distinguish student states from reference states, even when these cues offer little guidance for distributional alignment.
We observed this behavior in our early experiments. It closely resembles reward hacking in RL, where optimizing a proxy reward can undermine the intended objective.
To investigate this behavior, we designed a \textit{critic model} conditioned on the text prompt and noise level. At each denoising step, the critic scored the student's next latent and a reference latent noised to the same level.
The critic combined global, patch-level, and text-projection scores and was trained with a Bradley--Terry loss to rank reference latents above student latents. The student, in turn, was trained to narrow this score gap. In both experiments, we kept the student frozen during the first 200 training steps to warm up the critic.

\begin{figure}[t]
    \centering
    \includegraphics[width=\columnwidth]{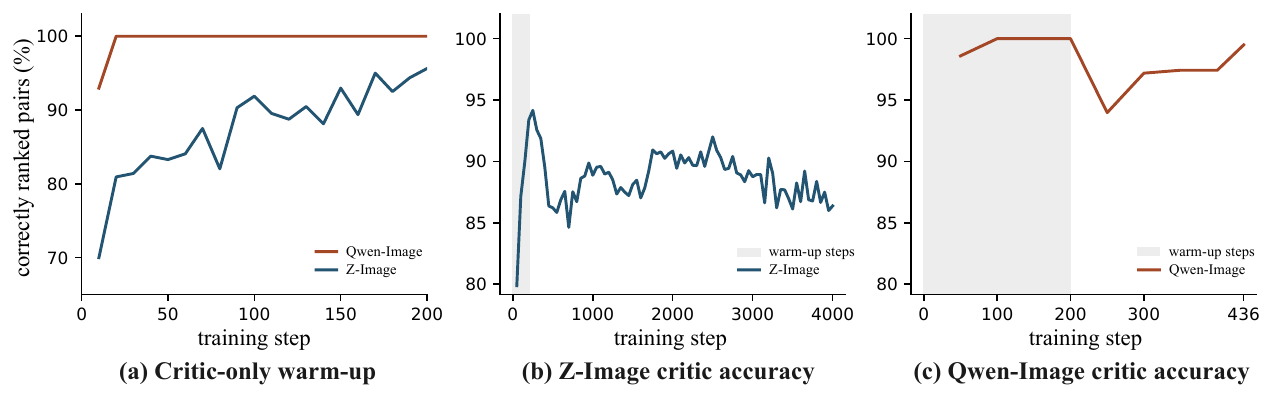}
    \caption{\textbf{Critic model accuracy during training.}
    Accuracy is the fraction of pairs in which the critic ranks the reference (teacher) state above the student state.
    \textbf{(a)} The Qwen-Image critic reaches near-perfect accuracy early in the 200-step critic-only warm-up (gray).
    \textbf{(b, c)} After warm-up, accuracy remains below 90\% for Z-Image but returns to nearly 100\% for Qwen-Image.}
    \label{fig:hacking}
\end{figure}

\paragraph{Alignment with Z-Image.}
Starting from the distilled Z-Image-Turbo checkpoint, the critic's ranking accuracy increased gradually during the 200-step warm-up period (\cref{fig:hacking}(a), (b)).
Its accuracy declined toward the end of training, suggesting that student and reference states became \textbf{harder} for the critic to distinguish, consistent with the intended training objective.
By step 1,200, high-frequency content in smooth regions had nearly doubled on our test benchmark. Although an increase in high-frequency content does not necessarily translate into richer visual details, this observation provides indirect evidence of reduced oversmoothing in the generated images.

\begin{table}[t]
    \centering
    \scriptsize
    \setlength{\tabcolsep}{0pt}
    \renewcommand{\arraystretch}{0.90}

    \caption{\textbf{Model-specific 8-step noise schedules.}
    Columns report the normalized noise level $\sigma_{k-1}$ at the start of denoising step $k$; all trajectories end at $\sigma_8=0$.}

    \begin{tabular*}{\columnwidth}{@{} l @{\hspace{8pt}\extracolsep{\fill}} *{8}{c} @{}}
        \toprule[1pt]
        \multirow{2}{*}{Model} & \multicolumn{8}{c}{Denoising step $k$ ($\sigma_{k-1}$)} \\
        \cmidrule(l{0pt}r{0pt}){2-9}
        & 1 & 2 & 3 & 4 & 5 & 6 & 7 & 8 \\
        \midrule
        HY-3.0-Instruct-Distil
            & 1.00 & 0.95 & 0.90 & 0.83 & 0.75 & 0.64 & 0.50 & 0.30 \\
        \textbf{HY-3.0-Instruct-Distil-DaRo}
            & 1.00 & 0.95 & 0.90 & 0.83 & 0.75 & 0.64 & 0.50 & 0.30 \\
        \midrule
        Qwen-Image (Lightning init.)
            & 1.00 & 0.95 & 0.90 & 0.83 & 0.75 & 0.64 & 0.50 & 0.30 \\
        \textbf{Qwen-Image-DaRo}\rule[-0.8ex]{0pt}{0pt}
            & 1.00 & 0.95 & 0.90 & 0.83 & 0.75 & 0.64 & 0.50 & 0.30 \\
        \cdashline{1-9}[1pt/2pt]
        \rule{0pt}{2.4ex}Qwen-Image-2.1-Turbo
            & 1.00 & 0.98 & 0.95 & 0.93 & 0.90 & 0.85 & 0.70 & 0.41 \\
        \textbf{Qwen-Image-2.1-Turbo-DaRo}
            & 1.00 & 0.98 & 0.95 & 0.93 & 0.90 & 0.85 & 0.70 & 0.41 \\
        \textbf{Qwen-Image-2.1-DaRo}
            & 1.00 & 0.97 & 0.93 & 0.85 & 0.70 & 0.41 & 0.21 & 0.09 \\
        \midrule
        Z-Image-Turbo (8-step init.)
            & 1.00 & 0.95 & 0.90 & 0.83 & 0.75 & 0.64 & 0.50 & 0.30 \\
        \textbf{Z-Image-Turbo-DaRo}
            & 1.00 & 0.95 & 0.90 & 0.83 & 0.75 & 0.64 & 0.50 & 0.30 \\
        \textbf{Z-Image-DaRo}
            & 1.00 & 0.95 & 0.90 & 0.83 & 0.75 & 0.64 & 0.50 & 0.30 \\
        \bottomrule[1pt]
    \end{tabular*}
    \label{tab:timestep}
\end{table}

\paragraph{Shortcut behavior with Qwen-Image.}
However, we observed a different pattern with the Qwen-Image series. We used the same critic design and trained the critic alone for the first 200 warm-up steps. As shown in \cref{fig:hacking}(a), (c), the critic reached nearly 100\% accuracy within a few steps (less than 30 steps), indicating that it could easily distinguish the generated student states from the constructed reference states. Its accuracy briefly dropped after warm-up and soon returned to nearly 100\%. 
Benchmark outputs showed that the model had already lost its image generation capability by this point,  so we stopped the training process.

We believe this happened because \textbf{the gap} between the student and reference states was \textbf{too large}. The newer Z-Image-Turbo model already generated images with a level of realism close to that of the reference images. The critic therefore had to learn finer distinctions between real reference states and fake student states, helping move the generated distribution toward the reference distribution. 
For Qwen-Image, directly running 8-step inference before training produced images whose quality differed substantially from that of the reference images, so the critic could distinguish them using simple low-level features.
This shortcut largely prevented the student from learning from the reference images, since the outcome of discriminator-based training depends on the quality of the critic's guidance.

\begin{table}[t]
    \centering
    \scriptsize
    \setlength{\tabcolsep}{0pt}
    \renewcommand{\arraystretch}{0.5}
    \newcommand{\negv}[1]{\textcolor{worse}{#1}}
    \caption{\textbf{Comparison of candidate Observers.}
    Degradation and Collapse report distance changes relative to Gap (\%). Negative values (\textcolor{worse}{red}) mean degraded or collapsed outputs fall closer to the references than initial samples. Eff.\ gives per-level computational efficiency relative to DINOv2 at block 6 ($1.00\textsuperscript{*}$).}
    \begin{tabular*}{\columnwidth}{@{} l @{\hspace{6pt}\extracolsep{\fill}} c ccc cc c @{}}
        \toprule[1pt]
        \multirow{2}{*}{Observer}
        & \multirow{2}{*}{Gap\,$\uparrow$}
        & \multicolumn{3}{c}{Degradation (\%)\,$\uparrow$}
        & \multicolumn{2}{c}{Collapse (\%)\,$\uparrow$}
        & \multirow{2}{*}{Eff.\,$\uparrow$} \\
        \cmidrule(lr){3-5}\cmidrule(lr){6-7}
        & & Grain & Blur & Wash. & Early & Late & \\
        \midrule
        Latent (none)
            & 1.40 & 49 & 24 & 2 & \negv{$-$61} & \negv{$-$68} & -- \\
        \midrule
        DINOv2-B, B3
            & 1.25 & 55 & 6  & \negv{$-$4}  & 79 & 141 & 1.50 \\
        \textbf{DINOv2-B, B6}
            & 1.50 & 8  & 7  & 0  & 57 & 126 & 1.00\textsuperscript{*} \\
        DINOv2-B, B9
            & 1.08 & 8  & 6  & 0  & 13 & 59  & 0.75 \\
        DINOv3-B, B3
            & 1.50 & 97 & 8  & \negv{$-$6}  & 72 & 126 & 2.70 \\
        DINOv3-B, B6\rule[-0.8ex]{0pt}{0pt}
            & 1.53 & 17 & 11 & \negv{$-$1}  & 54 & 111 & 1.47 \\
        \cdashline{1-8}[1pt/2pt]
        \rule{0pt}{2.3ex}CLIP-L, B6
            & 1.60 & 87 & 15 & \negv{$-$12} & 64 & 96  & 0.71 \\
        CLIP-L, B12
            & 1.77 & 28 & 17 & 3  & 32 & 90  & 0.41 \\
        SigLIP2, B14
            & 2.10 & 55 & 37 & 4  & 40 & 108 & 0.39 \\
        SigLIP2, B20\rule[-0.8ex]{0pt}{0pt}
            & 2.07 & 22 & 21 & 2  & 14 & 65  & 0.28 \\
        \cdashline{1-8}[1pt/2pt]
        \rule{0pt}{2.3ex}MAE-L, B12
            & 1.03 & 64 & \negv{$-$5} & 13 & 62 & 130 & 0.59 \\
        \midrule
        DINOv2 + SigLIP2
            & 1.78 & 32 & 22 & 2  & 48 & 117 & 0.28 \\
        \bottomrule[1pt]
    \end{tabular*}
    \label{tab:observer}
    \vspace{-0.5em}
\end{table}

\subsection{Layout under fewer steps}
\begin{figure}[t]
    \centering
    \includegraphics[width=\columnwidth]{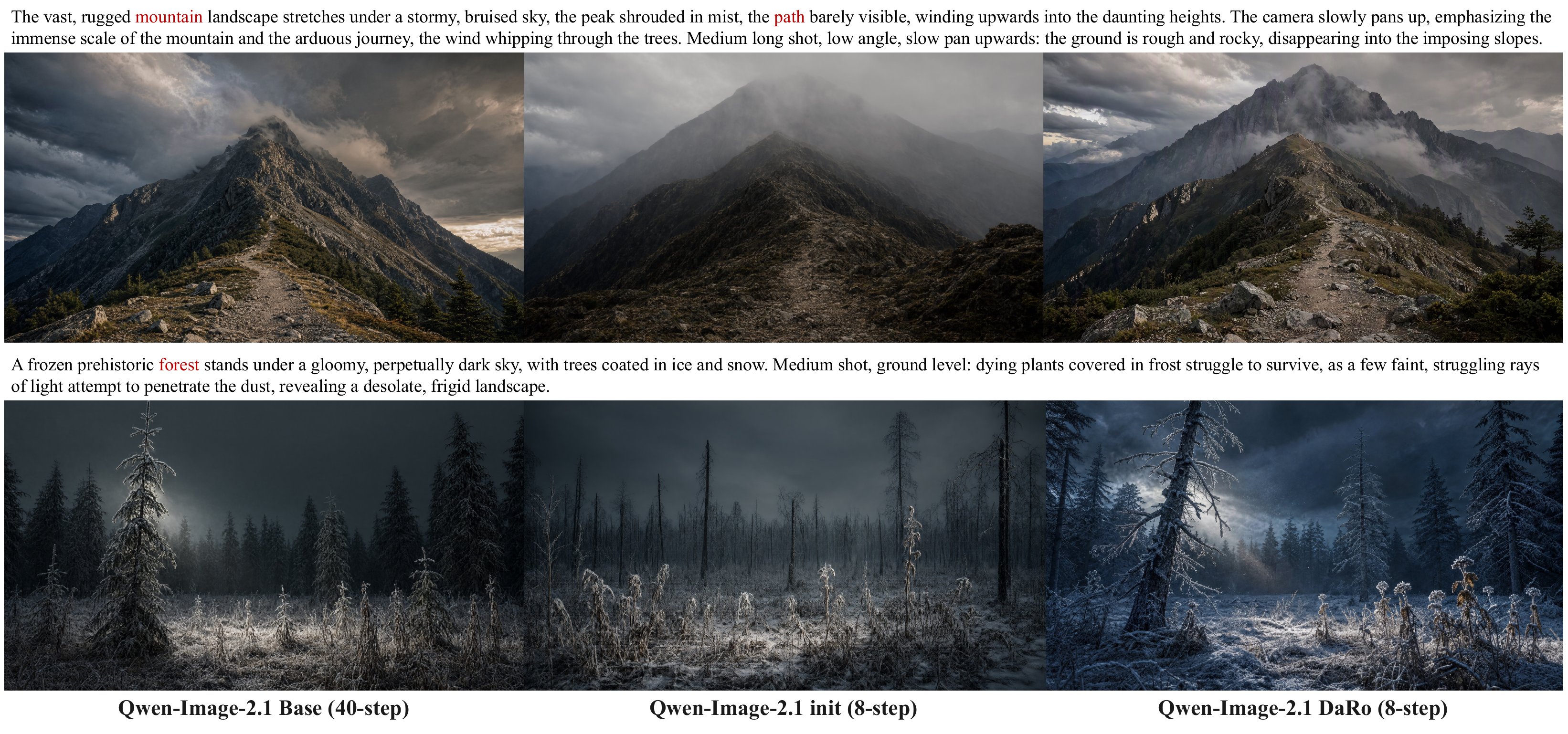}
    \caption{\textbf{Layout under fewer steps.} The 40-step Qwen-Image-2.1 base, 8-step initialization, and 8-step DaRo outputs show similar coarse layouts despite differences in texture and lighting.}
    \label{fig:layout}
\end{figure}

\paragraph{Layout stability.}
As discussed in \cref{sec:supervision}, our experiments show that with a suitable timestep schedule, a multi-step base model can retain most of the coarse layout without retraining when integrating the same learned velocity field in 8 steps instead of 40--50. This observation motivates the design of DaRo, allowing us to focus quality optimization on fine details. In \cref{fig:layout}, we illustrate this on Qwen-Image-2.1. With the prompt and initial noise fixed, the 8-step initialization largely preserves the mountain-ridge and forest layouts of the 40-step outputs, but with softer local details. This is precisely where DaRo excels: starting from blurred initializations, it restores textures and color tones close to the teacher images while preserving the original layout. In the second example, DaRo even produces a more visually striking forest composition, as the token features extracted by the Observer also receive layout-level supervision.

\begin{figure}[t]
    \centering
    \includegraphics[width=\columnwidth]{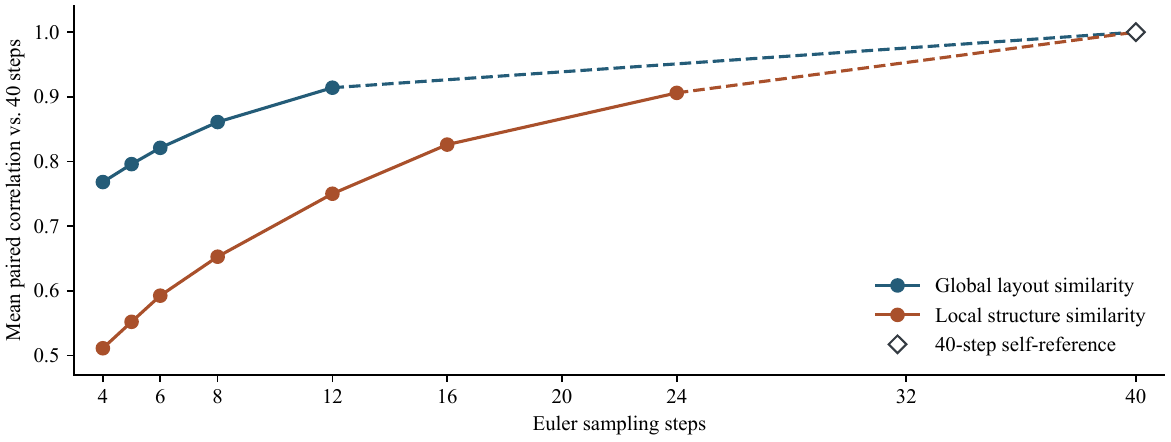}
    \caption{\textbf{Similarity across step counts.}
    With prompts and initial noise fixed, Qwen-Image-2.1 preserves global layout better than local structure at low step counts. Dashed lines link the last measurements to the 40-step self-reference (diamond).}
    \label{fig:layout2}
\end{figure}

To quantify this layout stability, \cref{fig:layout2} tracks mean similarity to the 40-step base outputs across 72 prompt--seed pairs. Global layout similarity already reaches 0.861 at 8 Euler steps versus 0.653 for local structure, rising to 0.914 and 0.750 at 12 steps, whereas local structure reaches 0.906 only at 24 steps. Overall scene arrangement is thus largely preserved at low step budgets, well before local structure matches the 40-step reference.

\paragraph{Timestep schedules.}
\vspace{-1.0em}
\cref{tab:timestep} lists the 8-step noise schedules used across models. Each DaRo variant shares the schedule of its corresponding initialization: Qwen-Image follows Qwen-Image-Lightning, Qwen-Image-2.1-Turbo-DaRo retains the official Turbo schedule, and Qwen-Image-2.1-DaRo shifts later steps toward lower noise levels when initialized from the 40-step base model.

\subsection{Why token matching aligns images}
\label{sec:token_to_image}
\begin{figure}[t]
    \centering
    \includegraphics[width=\columnwidth]{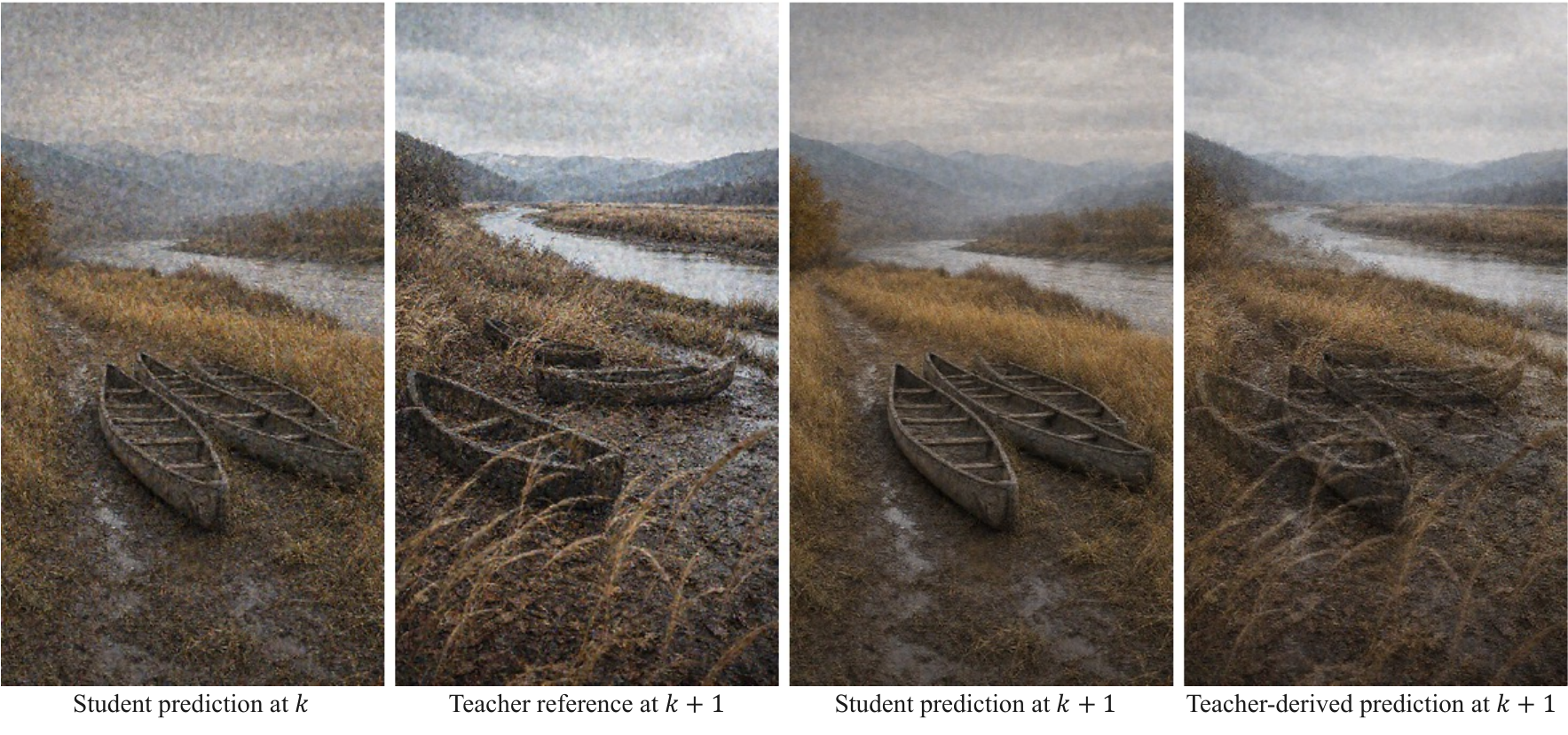}
    \caption{\textbf{Misaligned supervision in On-policy SFT.}
    From left to right: student prediction at $k$, teacher reference, student prediction, and teacher-derived prediction at $k+1$.
    Pointwise regression to an unpaired target shifts the boats toward the teacher's layout.}
    \label{fig:sft}
\end{figure}

Student rollouts and target images lack a natural correspondence in the on-policy setting, making direct SFT-style regression unsuitable (described in \cref{sec:intro}). As illustrated in \cref{fig:sft}, using an unpaired teacher image as a position-wise regression target \textbf{penalizes differences} in composition and detail, causing misleading supervision and blurrier outputs.
Comparing distributions directly avoids pairing individual samples, but doing so at the image level is computationally expensive if each rollout state is compared against the whole training set.
Even with mini-batch estimation or cached statistics, matching the image distribution for each prompt remains difficult with so few teacher images.
DaRo instead pools Observer tokens within each prompt, and below we illustrate how matching these token marginals aligns the image-level distributions.

\paragraph{Token matching as image-level MMD.}
Given a fixed prompt $c$ and corridor level $k\in\{1,\dots,K\}$, consider a student state $s_k\sim p_\theta^k$ and a noised target state $y_k\sim q^k$.
Mapping any state $u$ to $L$ normalized patch tokens $f_j(u)$ on the unit sphere $\mathbb{S}^{d-1}\subset\mathbb{R}^d$ (\cref{eq:token_bags}) defines the pooled token marginal $\mu_\theta^k=\mathbb{E}_{p_\theta^k}[\frac{1}{L}\sum_{j=1}^L\delta_{f_j(s_k)}]$ and, similarly, $\nu^k$ under $q^k$.
For unit-norm tokens ($\|\xi\|_2=1$), pairwise distance defines a positive-definite kernel $\kappa(\xi,\xi')=2-\|\xi-\xi'\|_2$~\cite{ED1}, which can be written as an inner product $\kappa(\xi,\xi')=\langle\psi(\xi),\psi(\xi')\rangle_{\mathcal{H}}$ in a Hilbert space $\mathcal{H}$.
Averaging a state's token features into one state-level representation $\Phi(u)=\frac{1}{L}\sum_{j=1}^L\psi(f_j(u))\in\mathcal{H}$ gives $\mathbb{E}_{p_\theta^k}[\Phi(s_k)]=\mathbb{E}_{\xi\sim\mu_\theta^k}[\psi(\xi)]$, turning the population energy distance in \cref{eq:token_ed} into an unpaired state-level MMD (Maximum Mean Discrepancy):
\begin{equation}
\begin{aligned}
    \mathrm{ED}\bigl(\mu_\theta^k,\nu^k\bigr)
    &=\big\|\mathbb{E}_{p_\theta^k}[\Phi(s_k)]-\mathbb{E}_{q^k}[\Phi(y_k)]\big\|_{\mathcal{H}}^2 \\
    &=\mathrm{MMD}_{\mathcal{K}}^2\bigl(p_\theta^k,q^k\bigr),
\end{aligned}
\label{eq:token_mmd}
\end{equation}
with set kernel $\mathcal{K}(u,u')=2-\frac{1}{L^2}\sum_{j,j'=1}^L\|f_j(u)-f_{j'}(u')\|_2$. On the compact sphere $\mathbb{S}^{d-1}$, $\mathrm{ED}(\mu_\theta^k,\nu^k)=0$ if and only if $\mu_\theta^k=\nu^k$~\cite{ED1}, and $\mathrm{ED}(\mu_\theta^k,\nu^k)\to 0$ implies $W_1(\mu_\theta^k,\nu^k)\to 0$ in Euclidean $1$-Wasserstein distance $W_1$.

\paragraph{From token marginals to image representations.}
While $\mu_\theta^k\to\nu^k$ directly aligns local patch statistics, \textbf{full-image self-attention} in the Observer extends this alignment to image-level features. Let $g(\mathcal{D}(u))\in\mathbb{R}^{d_g}$ be a bounded image-level feature with distributions $p_{\theta,g}^k$ and $q_g^k$ under $p_\theta^k$ and $q^k$. Suppose a $\gamma$-Lipschitz map $\rho:\mathbb{S}^{d-1}\to\mathbb{R}^{d_g}$ estimates $g(\mathcal{D}(u))$ from a single token $f_j(u)$, with mean error $\varepsilon_k(p)=\mathbb{E}_{u\sim p}[\frac{1}{L}\sum_{j=1}^L\|\rho(f_j(u))-g(\mathcal{D}(u))\|_2]$.
For independent uniform patch indices $J,J'\in\{1,\dots,L\}$, the random tokens $f_J(s_k)$ and $f_{J'}(y_k)$ follow $\mu_\theta^k$ and $\nu^k$. Lifting an optimal $W_1$-coupling of $(f_J(s_k),f_{J'}(y_k))$ to $(s_k,J,y_k,J')$, decomposing $\|g(\mathcal{D}(s_k))-g(\mathcal{D}(y_k))\|_2$ through $\rho(f_J(s_k))$ and $\rho(f_{J'}(y_k))$ via the triangle inequality, and taking expectations yields
\begin{equation}
    W_1\bigl(p_{\theta,g}^k,\,q_g^k\bigr)
    \le \gamma\,W_1\bigl(\mu_\theta^k,\,\nu^k\bigr)
    +\varepsilon_k(p_\theta^k)+\varepsilon_k(q^k).
    \label{eq:level_w1}
\end{equation}
Without global context (e.g., raw latents in \cref{tab:observer}), tokens lack scene information and $\varepsilon_k$ is large; with the Observer's self-attention, tokens encode global semantics, layout, and style alongside local texture, keeping $\varepsilon_k$ small.

\paragraph{Corridor transport to the target data distribution.}
Under stop-gradient (\cref{eq:grad}), $\ell_k$ updates only step $k$ from $s_{k-1}\sim p_\theta^{k-1}$. Coupling $(s_k,s_{k-1})$ via \cref{eq:sampler} with step size $\tau_k=\sigma_{k-1}-\sigma_k$ bounds each step's transport range:
\begin{equation}
    W_1\bigl(p_\theta^k,\,p_\theta^{k-1}\bigr)
    \le \tau_k\,\mathbb{E}_{p_\theta^{k-1}}\bigl\|v_\theta(s_{k-1},\sigma_{k-1},c)\bigr\|_2.
    \label{eq:step_budget}
\end{equation}
A terminal loss alone cannot easily correct a drifted $p_\theta^{K-1}$ within $\tau_K$, while full-rollout backpropagation compounds step Jacobians (\cref{fig:corridor_ablation,tab:ablation}). Starting from $p_\theta^0=q^0=\mathcal{N}(0,I)$, minimizing $\mathrm{ED}(\mu_\theta^k,\nu^k)$ across $k=1,\dots,K$ keeps $p_\theta^{k-1}$ close to $q^{k-1}$ through local $\tau_k$-scale updates on student-visited states. At $\sigma_K=0$, $\mathcal{D}(s_K)\sim p_\theta(\cdot\mid c)$ and $y_K=\mathcal{E}(x)$ for $x\sim p_{\mathrm{tgt}}(\cdot\mid c)$. Coupling $\mathcal{D}(\mathcal{E}(x))$ with $x$ adds the VAE reconstruction error $\varepsilon_{\mathrm{vae}}=\mathbb{E}_{x\sim p_{\mathrm{tgt}}(\cdot\mid c)}\|g(\mathcal{D}(\mathcal{E}(x)))-g(x)\|_2$, and \cref{eq:level_w1} gives
\begin{equation}
\begin{aligned}
    W_1\bigl(p_{\theta,g},\,p_{\mathrm{tgt},g}\bigr)
    \le{}& \gamma\,W_1\bigl(\mu_\theta^K,\,\nu^K\bigr)+\varepsilon_{\mathrm{vae}} \\
    &+\varepsilon_K(p_\theta^K)+\varepsilon_K(q^K),
\end{aligned}
\label{eq:final_align}
\end{equation}
for generated and target feature distributions $p_{\theta,g}$ and $p_{\mathrm{tgt},g}$. The bound depends only on the terminal level, while the corridor makes reducing $W_1(\mu_\theta^K,\nu^K)$ attainable through local per-step corrections, aligning the generated image distribution with $p_{\mathrm{tgt}}(\cdot\mid c)$.

\begin{figure*}[t]
    \centering
    \includegraphics[width=\textwidth]{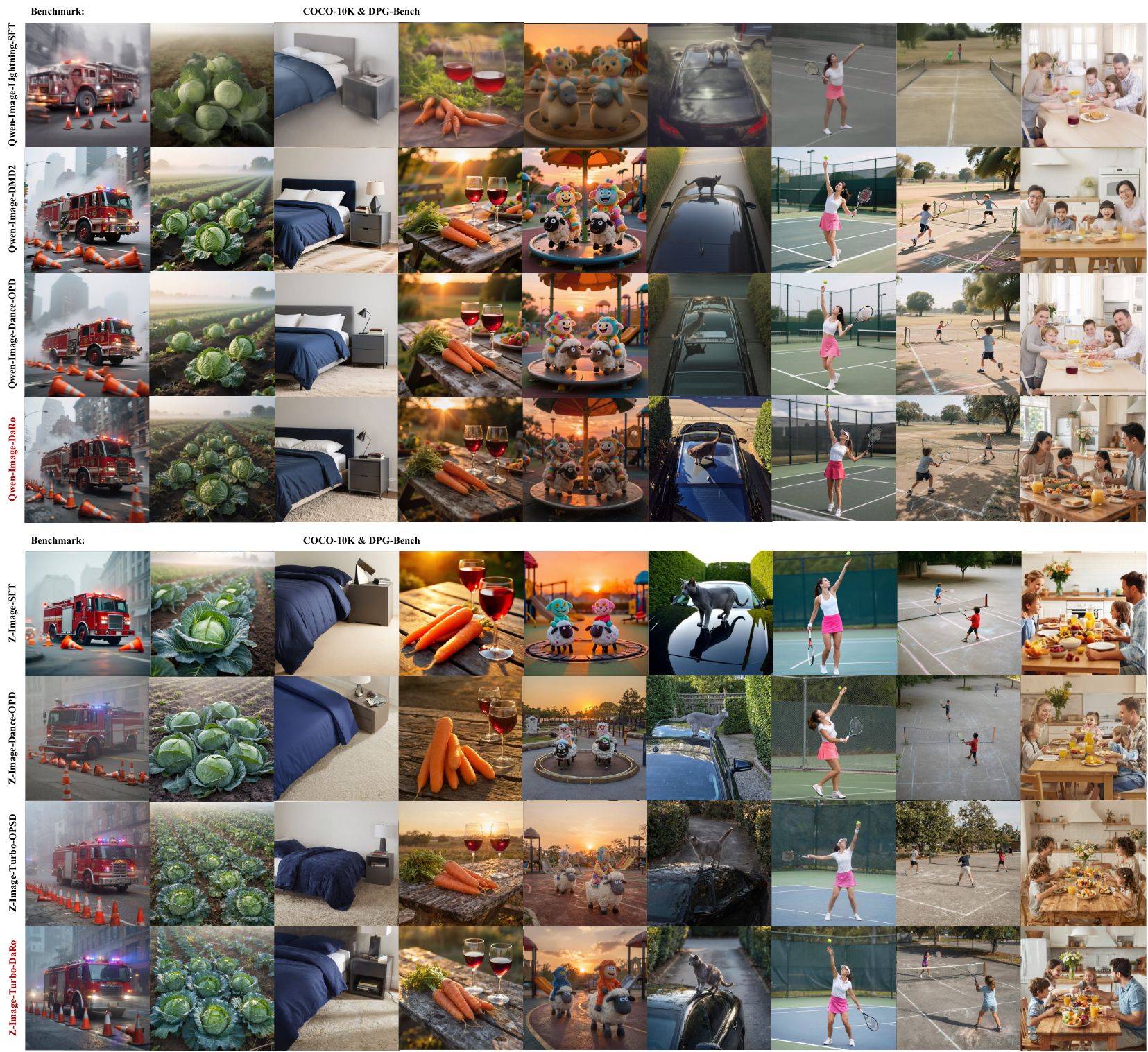}
    \caption{\textbf{Extended text-to-image generation results.}
    The top four rows compare Lightning-SFT, DMD2, Dance-OPD, and DaRo in the Qwen-Image backbone.
    The bottom four rows show SFT, Dance-OPD, Turbo-OPSD, and Turbo-DaRo in the Z-Image backbone.
    Each column shows images generated from the same prompt from COCO-10K or DPG-Bench.
    The DaRo variants are labeled in red.}
    \label{fig:t2i_app}
\end{figure*}

\begin{table*}[t]
    \centering
    \scriptsize
    \setlength{\tabcolsep}{3pt}
    \renewcommand{\arraystretch}{0.95}
    \caption{\textbf{Extended text-to-image generation results.}
    We report additional baselines for the Qwen-Image and Z-Image families.
    FID, CMMD, and HPSv3 are evaluated on COCO-2014 val 10K.
    DPG, CLIP score, and DINO/SigLIP feature similarity to teacher images are evaluated on DPG-Bench.
    All baselines except Dance-OPD series are trained on the GPT-Image-2.0 subset of DaRo-MD.}

    \begin{tabular*}{\textwidth}{
        @{\extracolsep{\fill}} c l c c ccc cccc @{}
    }
        \toprule[1pt]

        &
        \multirow{2}{*}{Model}
        & \multirow{2}{*}{Steps}
        & \multirow{2}{*}{\shortstack{Model\\size, B}}
        & FID $\downarrow$
        & CMMD $\downarrow$
        & HPSv3 $\uparrow$
        & DPG $\uparrow$
        & CLIP $\uparrow$
        & DINO $\uparrow$
        & SigLIP $\uparrow$ \\

        & & &
        & \multicolumn{3}{c}{COCO-2014 val 10K}
        & \multicolumn{4}{c}{DPG-Bench} \\

        \cmidrule(lr){0-2}
        \cmidrule(lr){3-4}
        \cmidrule(lr){5-7}
        \cmidrule(lr){8-11}

        \multirow{6}{*}{\shortstack{\textit{Qwen-Image}\\\textit{Series}}}
        & Qwen-Image-Lightning-SFT\textsuperscript{*}
        & 8 & 20 & 56.43 & 19.82 & 7.63 & 77.11 & 28.58 & 50.76 & 70.25 \\
        & Qwen-Image-Dance-OPD\textsuperscript{a}
        & 8 & 20 & 29.47 & 9.61 & 11.20 & 86.69 & 29.94 & 70.14 & 85.45 \\

        \cdashline{2-11}[1pt/2pt]

        & Qwen-Image-2.1-Turbo-SFT
        & 8 & 7 & 30.74 & 10.51 & 5.59 & 77.02 & 28.56 & 53.60 & 75.52 \\
        & Qwen-Image-2.1-Turbo-flow-grpo
        & 8 & 7 & 55.73 & 20.56 & 11.46 & 78.80 & 27.33 & 52.91 & 78.39 \\
        & Qwen-Image-2.1-Dance-OPD
        & 8 & 7 & 18.01 & 6.66 & 9.99 & 84.41 & 29.83 & 69.98 & 82.64 \\
        & Qwen-Image-2.1-iRDM
        & 8 & 7 & 24.34 & 8.41 & 11.41 & 84.39 & 29.73 & 70.72 & 86.75 \\

        \midrule

        \multirow{2}{*}{\textit{Z-Image}}
        & Z-Image-SFT
        & 50 & 6 & 15.97 & 6.61 & 10.83 & 85.82 & 29.91 & 68.64 & 86.77 \\
        & Z-Image-Dance-OPD
        & 8 & 6 & 14.87 & 5.10 & 9.33 & 84.88 & 29.81 & 67.54 & 84.02 \\

        \bottomrule[1pt]
    \end{tabular*}

    \begin{minipage}{\textwidth}
        \footnotesize
        \textsuperscript{*}This baseline is initialized from the Hugging Face checkpoint \texttt{lightx2v/Qwen-Image-Lightning}.
        \textsuperscript{a}All Dance-OPD variants use their corresponding base models as teachers, as Dance-OPD requires intermediate denoising predictions that are unavailable in the black-box setting.
    \end{minipage}
    \label{tab:t2i_app}
\end{table*}

\subsection{Alternative Observers}
\label{sec:observer}
As described in \cref{sec:setup}, we adopt DINOv2 block 6 as the Observer in our main experiments. More generally, any frozen image encoder whose tokens capture both global context and local detail can serve as an Observer.
Drawing on the multi-encoder perspective of representation distribution matching~\cite{iRDM}, we evaluate early, intermediate, and late blocks of self-supervised (DINOv2, DINOv3), language-supervised (CLIP, SigLIP2), and reconstruction-pretrained (MAE) encoders. We also consider computing token energy distance directly on raw VAE latents.

Before full-scale training, we evaluate each candidate on 32 prompts from the Midjourney subset of DaRo-MD, each with two reference and two held-out teacher images. To retain fine-grained details at a manageable computational cost, all image encoders process the same four native-resolution $448$-pixel crops, with \cref{eq:token_ed} computed over the resulting tokens.
In \cref{tab:observer}, Gap quantifies the effect size separating 4-step distilled Qwen-Image-2.1 samples from held-out teacher images in terms of their distances to the references. Degradation and Collapse measure changes in distance relative to this gap under three image degradations (grain, blur, and washout) and across two previously collapsed checkpoints, respectively. Negative values indicate that degraded or collapsed outputs are closer to the references than the initial samples. Efficiency measures forward--backward throughput per corridor level relative to DINOv2 block 6.

As shown in \cref{tab:observer}, direct latent matching proves unsuitable, assigning smaller distances to both collapsed checkpoints than to the initial samples. Several alternative encoders exhibit promising discrimination, with multi-encoder combinations (e.g., DINOv2 + SigLIP2) further improving discrimination at the cost of computational efficiency.
While shallow blocks can be insensitive to washout and deeper blocks incur higher computational costs, DINOv2 block 6 strikes a favorable balance among efficiency, sensitivity to collapse, and training stability in our preliminary experiments. We leave the exploration of stronger Observers and multi-encoder designs to future work.

\begin{table}[t]
    \centering
    \scriptsize
    \setlength{\tabcolsep}{0pt}
    \renewcommand{\arraystretch}{0.95}
    \caption{\textbf{Unguided class-conditional generation on ImageNet-1K 256$\times$256.}
    All models use 50K class-balanced samples with $\text{CFG}=1.0$. FD$_{\text{Sig}}$ and CMMD use held-out encoders.
    SiT-XL/2 variants share one Euler sampler and evaluation pipeline.}
    \begin{tabular*}{\columnwidth}{
        @{\extracolsep{\fill}} l c ccccc cc @{}
    }
        \toprule[1pt]
        \multirow{2}{*}{Method}
        & \multirow{2}{*}{NFE}
        & \multicolumn{5}{c}{ADM Suite}
        & \multicolumn{2}{c}{Held-Out} \\
        \cmidrule(lr){3-7}
        \cmidrule(lr){8-9}
        &
        & FID$\downarrow$
        & sFID$\downarrow$
        & IS$\uparrow$
        & Prec.$\uparrow$
        & Rec.$\uparrow$
        & FD$_{\text{Sig}}$$\downarrow$
        & CMMD$\downarrow$ \\
        \midrule
        ADM
            & 250 & 10.94 & 6.02  & 101.0 & 0.69 & 0.63 & --    & --   \\
        DiT-XL/2
            & 250 & 9.62  & 6.85  & 121.5 & 0.67 & 0.67 & --    & --   \\
        \midrule
        SiT-XL/2 (Base)
            & 250 & 9.90 & \underline{6.47} & 124.6 & 0.67 & \textbf{0.68} & 14.34 & 0.58 \\
        SiT-XL/2 (Init)
            & 4   & 95.03 & 59.72 & 23.1  & 0.21 & 0.51 & 36.52 & 2.01 \\
        + SFT
            & 4   & 100.46 & 63.25 & 21.2 & 0.19 & 0.52 & 37.29 & 2.06 \\
        \textbf{SiT-XL/2-DaRo} (10K)
            & 4   & \textbf{6.47} & \textbf{5.82} & \underline{156.9} & \underline{0.77} & \underline{0.56} & \textbf{11.51} & \textbf{0.41} \\
        \textbf{SiT-XL/2-DaRo} (20K)
            & 4   & \underline{7.37} & 7.16 & \textbf{158.2} & \textbf{0.79} & 0.52 & \underline{12.01} & \underline{0.43} \\
        \bottomrule[1pt]
    \end{tabular*}
    \label{tab:imagenet}
\end{table}

\section{Extended results}
We present extended text-to-image generation results for additional OPD, RL, and SFT baselines.
These experiments exclude training efficiency and human preference evaluations.

\paragraph{Additional quantitative comparisons.}
\cref{tab:t2i_app} reports additional baselines for the Qwen-Image and Z-Image families. Since Dance-OPD requires intermediate predictions, each variant uses its own base model as the teacher.
On Qwen-Image-2.1, whose 40-step base model is already strong on COCO-10K, Dance-OPD retains most of that quality in 8 steps (18.01 FID and 6.66 CMMD vs.\ 17.59 and 6.65 in \cref{tab:t2i}).
On Qwen-Image, by contrast, DaRo learns directly from GPT-Image-2.0 images and matches that target more closely than Dance-OPD, raising DINO from 70.14 to 79.79 and SigLIP from 85.45 to 90.72. These gains show how external image supervision shifts the generated distribution beyond that of the base-model teacher.

\paragraph{Additional qualitative comparisons.}
\cref{fig:t2i_app} compares DaRo with SFT, DMD2, Dance-OPD, and OPSD on Qwen-Image and Z-Image. Across the SFT baselines, fine-tuning a multi-step base model yields cleaner visuals than applying SFT directly to a few-step checkpoint, yet direct SFT on teacher images still struggles to shift outputs toward the target distribution.
On Qwen-Image, DMD2 and Dance-OPD primarily recover the base model's generation quality and largely retain its visual style in few-step sampling. On Z-Image, target-guided adaptation moves both OPSD and DaRo beyond the base model's output distribution, yielding richer detail in the examples shown. Together, these results confirm that DaRo generalizes effectively across model architectures.

\section{ImageNet-1K generation}
\paragraph{Setup.}
We evaluate DaRo on ImageNet-1K $256\times256$ using real training images directly as targets.
Starting from SiT-XL/2 ($675$M), we train a $4$-step unguided Euler sampler ($\text{CFG}=1.0$) for $20$K steps ($\approx 4$ epochs; batch size $256$, learning rate $10^{-5}$, EMA $0.9995$).
Each step draws $8$ classes ($N=32$ rollouts and $M_i=64$ real latents per class) and evaluates \cref{eq:token_ed} with whole-image ($224\times224$) DINOv2-B~\cite{dinov2} block-6 features.
We report ADM metrics (FID~\cite{fid}, sFID, IS, Precision, Recall) and held-out $\text{FD}_{\text{SigLIP2}}$~\cite{siglip} ($\text{FD}_{\text{Sig}}$, $\times 100$) and CMMD~\cite{CMMD,fd-loss,iRDM} on $50$K class-balanced samples.

\paragraph{Results.}
In \cref{tab:imagenet}, reducing unguided SiT-XL/2 from $250$ to $4$ steps severely degrades quality ($95.03$ FID, $23.1$ IS, and $0.21$ Precision), and standard flow-matching fine-tuning (+SFT) fails to improve few-step rollouts ($100.46$ FID).
At $10$K steps, DaRo restores few-step generation to $6.47$ FID, $5.82$ sFID, $156.9$ IS, $0.77$ Precision, and $0.56$ Recall, improving upon the $250$-step unguided SiT-XL/2 base ($9.90$ FID, $6.47$ sFID) at $62.5\times$ fewer NFE.
On held-out encoders, DaRo also lowers $\text{FD}_{\text{Sig}}$ ($36.52 \to 11.51$) and CMMD ($2.01 \to 0.41$) relative to both the $4$-step initialization and the $250$-step base ($14.34$ and $0.58$), confirming genuine alignment to real images rather than Observer overfitting; training to $20$K steps further raises IS ($158.2$) and Precision ($0.79$) with a modest Recall trade-off ($0.56 \to 0.52$).

\section{User study}
We built an online arena with a real-time leaderboard to assess human preferences for images generated by DaRo and baseline models across different backbones.

\paragraph{Arena setup.}
The evaluation covered all models in \cref{tab:t2i}, with three excluded from the joint analysis below for technical reasons. The arena logs for the remaining 17 models contain 1,278 judgments from 21 volunteers across 28 sessions, including 976 cross-group judgments. Each session was designed to evaluate 50 image pairs, and scores below differ slightly from \cref{tab:t2i} as additional judgments were incorporated into the joint fit. In each blind pairwise trial, we showed two images generated by different models from the same prompt, with model identities hidden and left--right placement randomized. Evaluators selected their preferred image based on overall visual quality or marked a tie. The platform scheduled both within-group and cross-group comparisons, prioritized model pairs with fewer judgments, and avoided repeating prompts within a session.

\begin{figure}[t]
    \centering
    \includegraphics[width=\columnwidth]{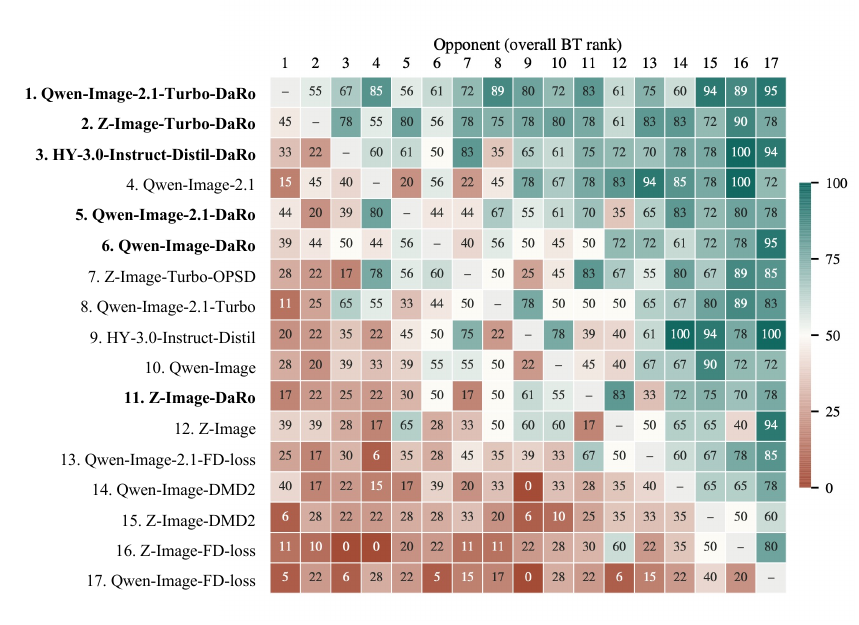}
    \caption{\textbf{Pairwise human preference.}
    We collected 1,278 judgments across all 136 pairs of 17 models.
    Each cell shows the row model's win rate (\%) against the column model,
    with ties counted as half-wins. Both axes are ordered by BT rank.
    }
    \label{fig:us}
\end{figure}

\paragraph{Leaderboard results.}
\cref{tab:us} ranks the models by their Bradley--Terry (BT) scores and reports the observed tie-adjusted win rate and judgment count on each benchmark, along with the mean predicted win probability against all other models. The pairwise matrix in \cref{fig:us} shows direct head-to-head comparisons: both axes follow the overall BT ranking, and each cell gives the row model's tie-adjusted win rate against the column model. The top three models come from the Qwen-Image-2.1, Z-Image, and HY-3.0 families, respectively, and all three use DaRo.

\begin{table}[t]
    \centering
    \scriptsize
    \setlength{\tabcolsep}{0pt}
    \renewcommand{\arraystretch}{0.95}

    \definecolor{arenaGold}{HTML}{805600}
    \definecolor{arenaGoldBg}{HTML}{F7E4AA}
    \definecolor{arenaSilver}{HTML}{46576B}
    \definecolor{arenaSilverBg}{HTML}{E3EAF1}
    \definecolor{arenaBronze}{HTML}{824930}
    \definecolor{arenaBronzeBg}{HTML}{F3E1D7}

    \newcommand{\arenavote}[2]{%
        #1\textsubscript{\textcolor{gray}{(#2)}}}
    \newcommand{\arenarank}[2]{%
        \begingroup
        \setlength{\fboxsep}{1pt}%
        \colorbox{#1Bg}{\makebox[1.1em][c]{\textcolor{#1}{\textbf{#2}}}}%
        \endgroup}
    \newcommand{\arenatop}[2]{\textcolor{#1}{\textbf{#2}}}

    \caption{\textbf{Arena leaderboard.}
    The study involved 21 human volunteers across 28 evaluation sessions.
    Benchmark columns report observed win rates (\%), counting each tie
    as half a win. Subscripts indicate the number of judgments.
    Mean Prob.\ is the average predicted win probability against the
    other 16 models under the Bradley--Terry (BT) model, in percent.
    Score expresses the fitted BT strength on an Elo scale centered at 1,000.}
    \label{tab:us}

    \begin{tabular*}{\columnwidth}{@{\extracolsep{\fill}} r l *{4}{c} @{}}
        \toprule[1pt]
        \multirow{2}{*}{No.} & \multirow{2}{*}{Model}
        & \multicolumn{2}{c}{Observed by benchmark}
        & \multicolumn{2}{c}{BT} \\
        \cmidrule(lr){3-4}
        \cmidrule(lr){5-6}
        & & COCO-10K & DPG-Bench & Mean Prob. & Score \\
        \midrule
        \arenarank{arenaGold}{1}
          & \arenatop{arenaGold}{Qwen-Image-2.1-Turbo-DaRo}
          & -- & \arenavote{74.7}{150} & 74.5 & \arenatop{arenaGold}{1193} \\
        \arenarank{arenaSilver}{2}
          & \arenatop{arenaSilver}{Z-Image-Turbo-DaRo}
          & \arenavote{76.9}{91} & \arenavote{66.9}{59} & 73.0
          & \arenatop{arenaSilver}{1180} \\
        \arenarank{arenaBronze}{3}
          & \arenatop{arenaBronze}{HY-3.0-Instruct-Distil-DaRo}
          & \arenavote{69.4}{93} & \arenavote{57.8}{58} & 64.8
          & \arenatop{arenaBronze}{1113} \\
         4 & Qwen-Image-2.1
           & --                   & \arenavote{60.3}{150} & 60.7 & 1081 \\
         5 & \textbf{Qwen-Image-2.1-DaRo}
           & --                   & \arenavote{58.6}{151} & 58.6 & 1066 \\
         6 & \textbf{Qwen-Image-DaRo}
           & \arenavote{58.8}{97}  & \arenavote{55.7}{53}  & 57.6 & 1058 \\
         7 & Z-Image-Turbo-OPSD
           & \arenavote{57.5}{100} & \arenavote{55.0}{50}  & 56.4 & 1049 \\
         8 & Qwen-Image-2.1-Turbo
           & --                   & \arenavote{56.0}{150} & 56.1 & 1047 \\
         9 & HY-3.0-Instruct-Distil
           & \arenavote{66.7}{90}  & \arenavote{36.7}{60}  & 55.0 & 1039 \\
        10 & Qwen-Image
           & \arenavote{54.0}{101} & \arenavote{40.8}{49}  & 49.7 & 1001 \\
        11 & \textbf{Z-Image-DaRo}
           & \arenavote{51.6}{93}  & \arenavote{41.2}{57}  & 47.6 &  985 \\
        12 & Z-Image
           & --                   & \arenavote{47.4}{151} & 47.1 &  981 \\
        13 & Qwen-2.1-FD-loss
           & \arenavote{50.0}{96}  & \arenavote{32.7}{55}  & 43.8 &  957 \\
        14 & Qwen-Image-DMD2
           & \arenavote{39.1}{96}  & \arenavote{26.4}{55}  & 34.4 &  885 \\
        15 & Z-Image-DMD2
           & \arenavote{30.9}{94}  & \arenavote{22.3}{56}  & 27.5 &  827 \\
        16 & Z-Image-FD-loss
           & \arenavote{27.1}{94}  & \arenavote{24.6}{57}  & 26.2 &  815 \\
        17 & Qwen-Image-FD-loss
           & \arenavote{19.5}{95}  & \arenavote{12.7}{55}  & 17.1 &  722 \\
        \bottomrule[1pt]
    \end{tabular*}
\end{table}

\section{Details of DaRo-MD}
\begin{figure*}[t]
    \centering
    \includegraphics[width=\textwidth]{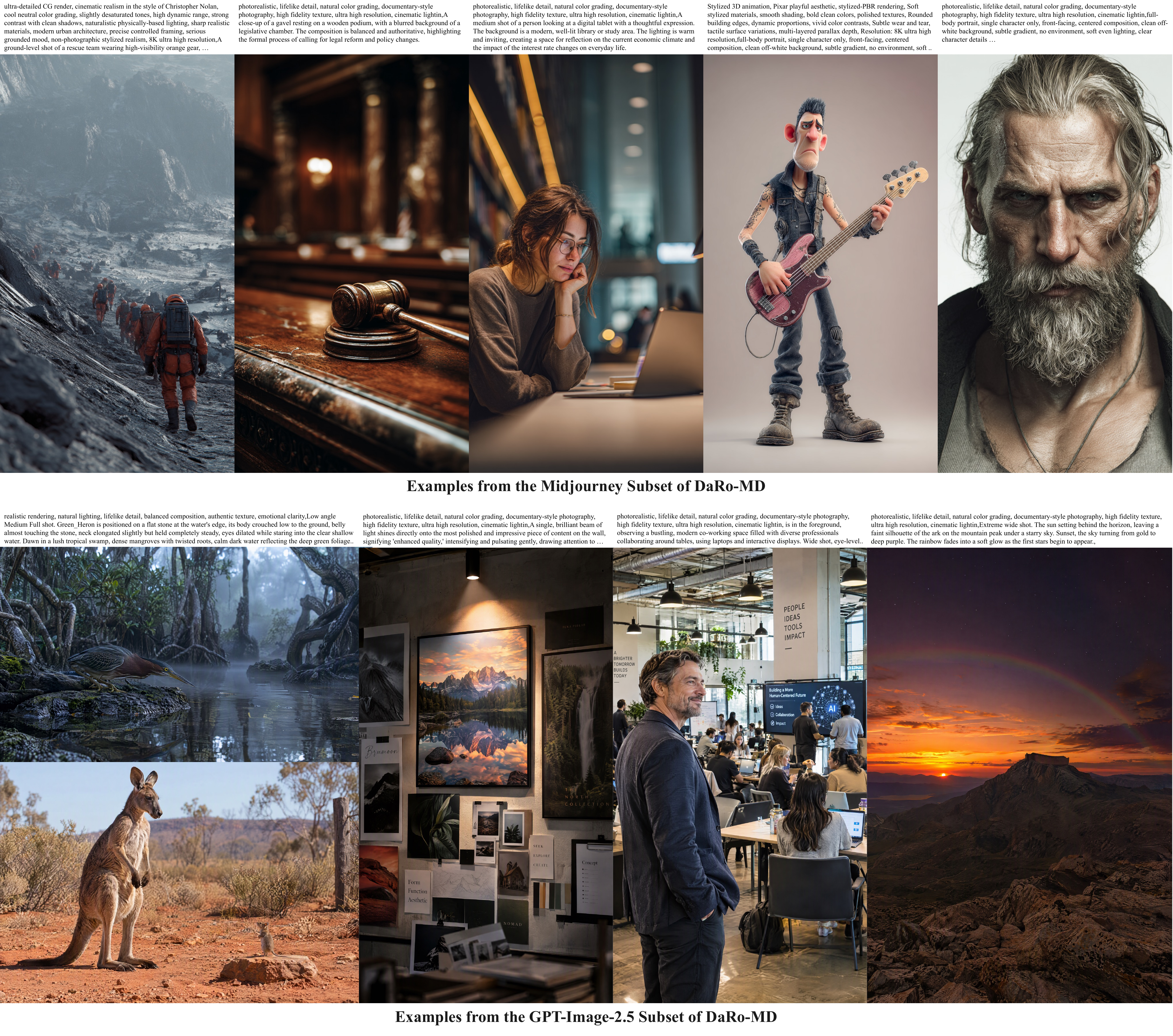}
    \caption{\textbf{Examples from the Midjourney and GPT-Image-2.5 subsets of DaRo-MD.}
    Each example pairs a text prompt with the corresponding image generated by the teacher model.
    The examples span a range of subjects, visual styles, and aspect ratios.}
    \label{fig:daro-md}
\end{figure*}

As described in \cref{sec:setup}, we construct the DaRo Multi-Distribution Dataset (DaRo-MD) to evaluate how effectively DaRo adapts a base model to diverse target image distributions. Our main training runs use the GPT-Image-2.0 (200K) and Qwen-Image-2.1 (100K) subsets, where the latter is generated by the base model itself with multi-step sampling.
To study transfer across target distributions, we train separately on the Midjourney (20K) and GPT-Image-2.5 (20K) subsets.
DaRo-MD also includes 20K images from Nano Banana Pro to broaden source coverage, though this subset has not been used in our training runs.
Each image is paired with its generation prompt, spanning resolutions from 1.5 to 4 MP across varied aspect ratios (\cref{fig:daro-md}).
We will progressively release DaRo-MD on our project page (\href{https://baojudezeze.github.io/DaRo/}{https://baojudezeze.github.io/DaRo/}).

\section{Visualization}
\begin{figure*}[t]
    \centering
    \includegraphics[width=0.90\textwidth]{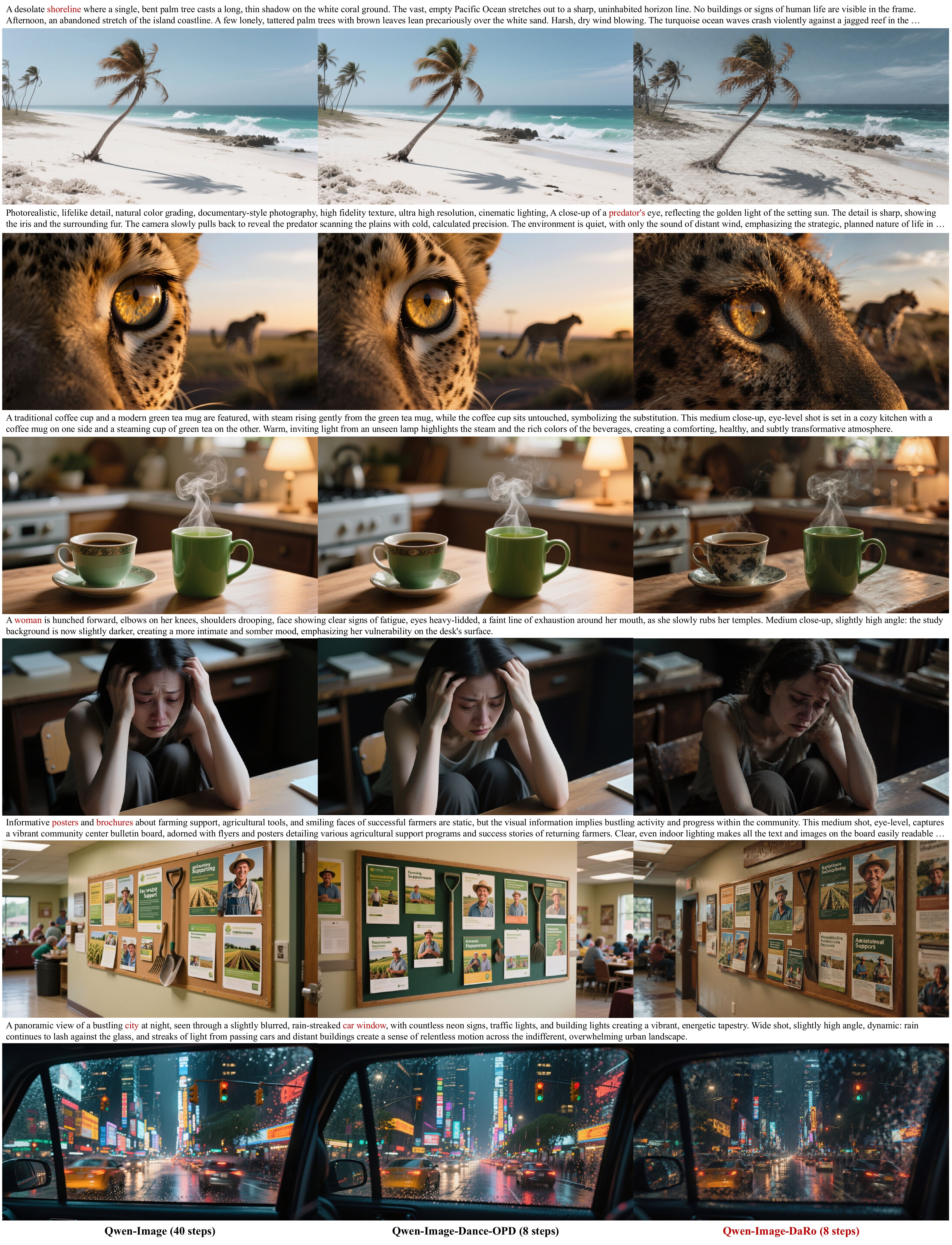}
    \caption{\textbf{Additional visual results for Qwen-Image on DaRo-MD Bench.}
    Each row shows outputs generated from the same benchmark prompt by
    Qwen-Image (50 steps), Qwen-Image-Dance-OPD (8 steps), and
    Qwen-Image-DaRo (8 steps), from left to right.}
    \label{fig:t2i_app2}
\end{figure*}

\begin{figure*}[t]
    \centering
    \includegraphics[width=\textwidth]{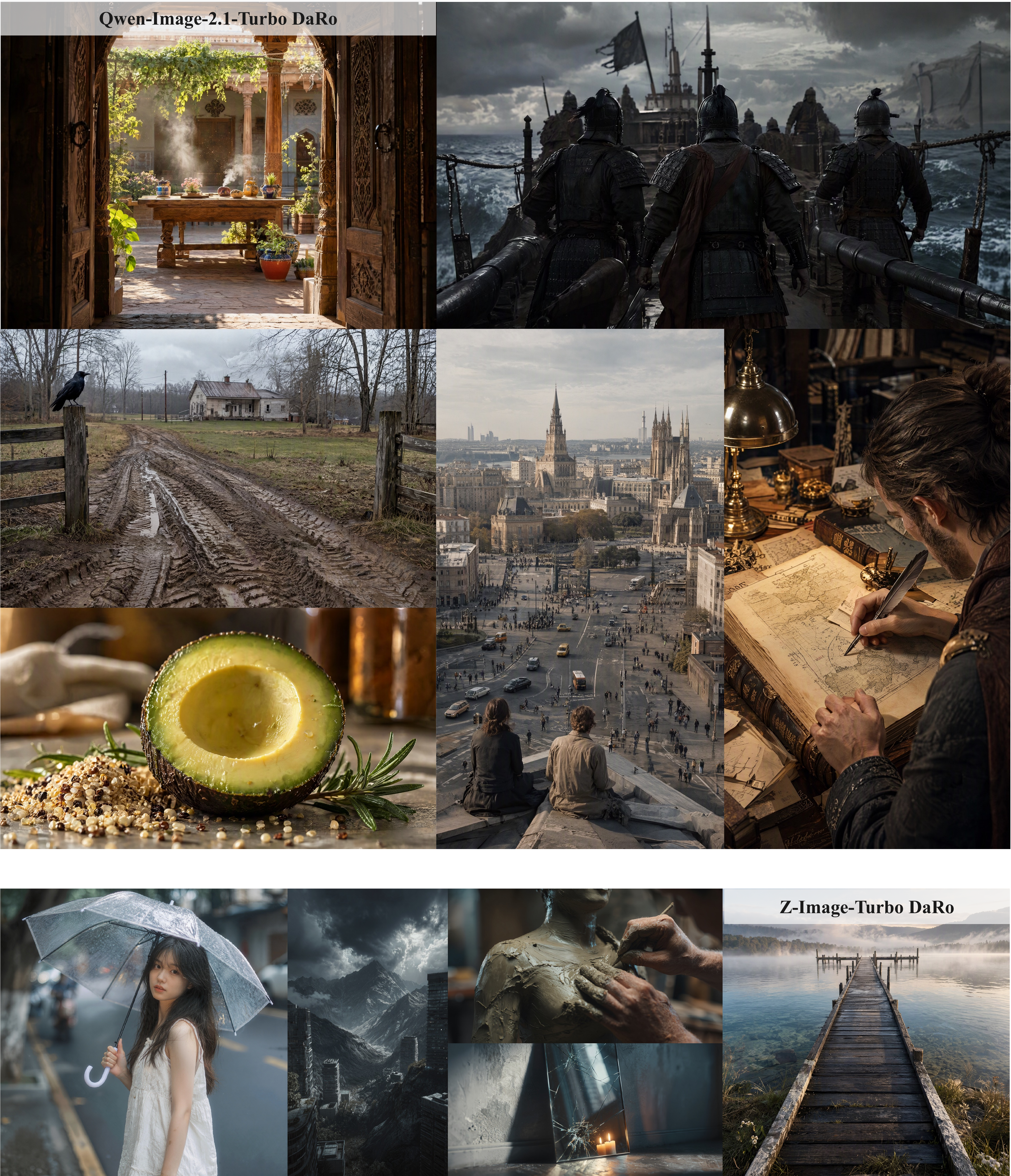}
    \caption{\textbf{Additional visual results on DaRo-MD Bench.}
    We show images generated by DaRo with Qwen-Image-2.1-Turbo and Z-Image-Turbo.}
    \label{fig:t2i_app3}
\end{figure*}

\begin{figure*}[t]
    \centering
    \includegraphics[width=\textwidth]{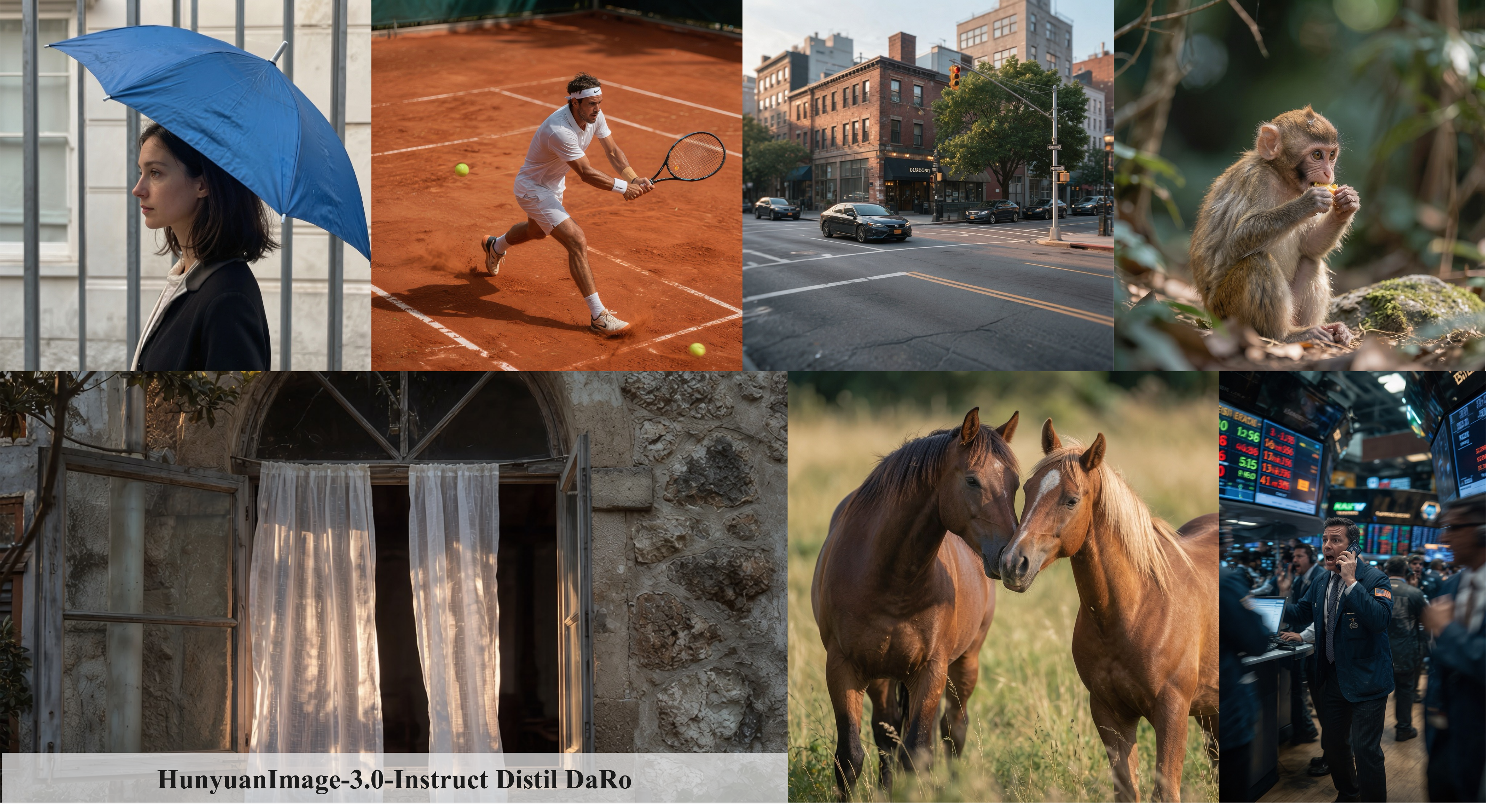}
    \caption{\textbf{Additional visual results on DaRo-MD Bench.}
    We show images generated by DaRo with HunyuanImage-3.0-Instruct-Distil.}
    \label{fig:t2i_app4}
\end{figure*}

\cref{fig:t2i_app2,fig:t2i_app3,fig:t2i_app4} present additional qualitative results from DaRo on the DaRo-MD Benchmark across multiple backbones, including Qwen-Image, Qwen-Image-2.1, Z-Image, and HunyuanImage-3.0-Instruct-Distil.

\section{Limitations and future work}
\paragraph{Limitations.}
Compared with white-box teacher supervision, DaRo imposes weaker constraints on fine-grained geometric structures, such as text rendering and intricate architectural lines. This limitation is partly inherent to the black-box setting, where only a finite set of target samples is available.
When a powerful teacher is accessible, its velocity or score field provides rich distributional supervision through dense, state-wise guidance. Without access to teacher internals, DaRo relies solely on a few unpaired target images per prompt.
Although full-image self-attention enables Observer tokens to capture global semantics, lighting, and coarse layout (\cref{sec:token_to_image}), pooling tokens without explicit spatial correspondence constrains precise part-level geometry only indirectly.
White-box distillation therefore remains preferable when an ideal teacher is openly available, whereas DaRo enables the student to surpass its accessible base model by learning from black-box outputs or real data.
Moreover, the quality of supervision is bounded by the representational capacity of the frozen Observer (\cref{eq:level_w1,tab:observer}), and evaluating $\mathcal{D}$ and $\phi$ at every corridor level incurs additional pixel-space decoding and feature extraction costs relative to purely latent-space objectives.

\paragraph{Future work.}
In practice, this structural limitation is considerably less pronounced in distilled Turbo models, where prior teacher-based distillation already preserves structural integrity under few-step sampling, allowing subsequent DaRo post-training to achieve high visual quality.
This observation suggests a natural direction for combining teacher-based and data-driven supervision. Throughout the rollout, the accessible base model could provide structural and layout guidance, while DaRo aligns fine-grained visual details with external target images. Such complementary supervision could preserve precise geometry while allowing the output distribution to evolve beyond that of the base model.
On the representation side, combining DINOv2 with other image encoders (\cref{tab:observer}) may further improve structural fidelity by capturing complementary features. Developing noise-aware Observers directly in latent space could also provide more direct supervision along the corridor while reducing computational overhead.
Beyond image generation, we plan to extend DaRo to video generation, where powerful proprietary models likewise expose only final outputs without access to intermediate states. A central challenge will be enhancing fine-grained details and texture fidelity across frames while maintaining temporal consistency.

\end{document}